\documentclass[conference]{IEEEtran}
\IEEEoverridecommandlockouts

\usepackage{cite}
\usepackage{amsmath,amssymb,amsfonts,amsthm}
\usepackage{graphicx}
\usepackage{textcomp}
\usepackage{xcolor}
\usepackage{booktabs}
\usepackage{multirow}
\usepackage{makecell}
\usepackage{pifont}
\usepackage{bm}
\usepackage{algorithm}

\usepackage{fontawesome5}
\usepackage{xcolor}

\definecolor{pink}{HTML}{E75480}
\usepackage{algpseudocode}
\usepackage{listings}
\usepackage{tikz}
\usetikzlibrary{arrows.meta,positioning,fit,backgrounds,calc}
\usepackage{pgfplots}
\pgfplotsset{compat=1.17}
\usepgfplotslibrary{groupplots}
\usepackage[hidelinks]{hyperref}

\newcommand{\name}{RelScan}
\newcommand{\ovql}{OVQL}
\newcommand{\eg}{e.g.,\ }
\newcommand{\ie}{i.e.,\ }

\newcommand{\op}[1]{\texttt{#1}}
\newcommand{\IS}{\op{IS}}
\newcommand{\NEAR}{\op{NEAR}}
\newcommand{\ABOVE}{\op{ABOVE}}

\newcommand{\R}{\mathcal{R}}          
\newcommand{\Fseg}{\mathcal{F}}       
\newcommand{\tok}{\mathbf{t}}         
\newcommand{\pool}{\mathbf{g}}        
\newcommand{\img}{\mathbf{v}}         
\newcommand{\clip}{\mathbf{c}}        
\newcommand{\dense}{\mathbf{f}}       
\newcommand{\pdense}{p_{\text{dense}}}
\newcommand{\pseg}{p_{\text{seg}}}
\newcommand{\pimg}{p_{\text{img}}}
\newcommand{\prel}{p_{\text{relay}}}
\newcommand{\softmax}{\operatorname{softmax}}

\newcommand{\best}[1]{\textbf{#1}}

\newcommand{\cmark}{\ding{51}}
\newcommand{\xmark}{\ding{55}}
\newcommand{\pmark}{(\ding{51})}

\newtheorem{proposition}{Proposition}

\definecolor{cbase}{RGB}{150,150,150}
\definecolor{cours}{RGB}{214,39,40}
\definecolor{cdec}{RGB}{31,119,180}
\definecolor{cdb}{RGB}{44,160,44}
\definecolor{corange}{RGB}{255,127,14}

\lstdefinelanguage{OVQL}{
  morekeywords={SELECT,WHERE,AND,OR,NOT,LIMIT,THRESHOLD,IS,NEAR,ABOVE,BELOW,ON,CONTAINS},
  sensitive=true, morestring=[b]',
}
\begin{document}

\title{RelScan: Open-Vocabulary Object Relations for 3D Scans with Query-Time Semantic Cracking}

\author{
\IEEEauthorblockN{Soham Pahari\IEEEauthorrefmark{1}, Mohammad Farukh Hashmi\IEEEauthorrefmark{2}, M Srinivas\IEEEauthorrefmark{2}}
\IEEEauthorblockA{\IEEEauthorrefmark{1}Indian Statistical Institute, Kolkata, India\\
soham.p\_t@isical.ac.in}
\IEEEauthorblockA{\IEEEauthorrefmark{2}National Institute of Technology, Warangal, India\\
\{mdfarukh, msv\}@nitw.ac.in}
\\
{\normalsize
\textcolor{pink}{\faGlobe}\ Project Page:
\url{https://sohamrsch.github.io/relscan/}
}
}

\maketitle

\begin{abstract}
3D scans of rooms, buildings, and streets are now collected at scale, and users want to ask them questions such as ``which chairs are near a whiteboard''. Existing open-vocabulary 3D methods store a feature vector per point or per object and answer a question by its cosine similarity to a text embedding. Such scores are not calibrated, they cannot express relations between objects, and the stored data is never improved by the questions that users ask.
We present \textbf{\name}, a system that turns a 3D scan into an open-vocabulary object database. A scan is ingested once into an \textit{object relation}, with one tuple per object that stores its geometry and its open-vocabulary evidence from geometry and, when available, images. Open-vocabulary predicates receive calibrated probabilistic semantics, and an open-vocabulary query language (\ovql) combines them with spatial and boolean operators. When no stored object can answer a query, \textit{semantic cracking} creates the missing object and admits it only after it is verified.
Under the protocol of a recent online mapping system, \name\ is better on all five metrics on Replica, including 24.7 vs.\ 8.5 strict instance AP. \ovql\ answers relational queries more accurately than embedding the whole phrase (22.6 vs.\ 17.7 AP50 on S3DIS), with an expected calibration error of 0.015 to 0.022 on five datasets. A query takes 0.8~ms instead of 8.8~s for re-processing the scan, and spatial joins over 1.2 million objects take 2.6~ms. \\ \textcolor{pink}{\faGithub\ Code:} \url{https://github.com/suhanpahari/RelScan}
\end{abstract}
\section{Introduction}
\label{sec:intro}

3D scans are now collected at scale with RGB-D cameras, laser scanners, and LiDAR sensors~\cite{scannet,s3dis,nuscenes}, and they are increasingly used for facility management, robotics, and AR/VR. What users want from these scans are \textit{objects and their relations}: ``find every fire extinguisher on this floor'', ``which chairs are near a whiteboard'', or ``what is this thing I clicked on''. Answering such questions needs an open vocabulary, because user questions contain words such as \textit{whiteboard} or \textit{thermos} that are not in any fixed label set.

\begin{figure}[t]
\centering
\resizebox{\columnwidth}{!}{%
\begin{tikzpicture}[
  font=\sffamily\small,
  box/.style={draw, rounded corners=2pt, minimum height=0.85cm, align=center, inner sep=3pt},
  scan/.style={box, fill=gray!15, minimum width=1.4cm},
  net/.style={box, fill=cbase!35, minimum width=2.3cm},
  rel/.style={box, fill=cdb!15, minimum width=2.5cm},
  q/.style={box, fill=cdec!12, minimum width=2.5cm},
  arr/.style={-{Stealth[length=2mm]}, thick},
  lab/.style={font=\sffamily\footnotesize\bfseries, anchor=west},
  t/.style={font=\sffamily\scriptsize, text=cours}
]
\node[lab] at (-0.9,1.55) {(a) Prior systems: one vector per object, answer by cosine};
\node[scan] (s1) at (0,0.6) {3D scan\\[-1pt]{\scriptsize + images}};
\node[net] (n1) at (3.1,0.6) {object vectors\\[-1pt]{\scriptsize (CLIP / SigLIP)}};
\node[q, minimum width=2.6cm] (q1) at (2.95,-0.6) {\textit{``chair near}\\\textit{whiteboard''}};
\node[box, minimum width=2.2cm, fill=cours!8] (a1) at (6.3,0.0) {top cosine\\[-1pt]{\scriptsize uncalibrated, no relation}};
\draw[arr] (s1) -- (n1);
\draw[arr] (n1.east) -- ++(0.25,0) |- (a1.west);
\draw[arr] (q1.east) -- ++(0.25,0) |- (a1.west);
\node[lab] at (-0.9,-1.55) {(b) \name: ingest once, query with semantics};
\node[scan] (s2) at (0,-2.55) {3D scan\\[-1pt]{\scriptsize XYZ (+ images)}};
\node[rel] (r2) at (3.4,-2.55) {object relation\\[-1pt]{\scriptsize oid $|$ geometry $|$ evidence}};
\node[q, font=\sffamily\scriptsize] (q2) at (8.1,-2.55) {\texttt{IS('chair') AND}\\\texttt{NEAR(IS('whiteboard'), 0.5)}};
\draw[arr] (s2) -- (r2) node[midway, above, t] {once};
\draw[arr] (q2) -- (r2) node[midway, above, t] {0.8 ms};
\node[box, fill=cdb!8, minimum width=2.5cm] (o2) at (3.4,-3.95) {calibrated $P$ per object\\[-1pt]{\scriptsize target + witness}};
\draw[arr] (r2) -- (o2);
\draw[arr, dashed, cdb!70!black] (4.6,-3.5) -| ($(r2.south east)+(-0.3,0)$);
\node[font=\sffamily\scriptsize, text=cdb!60!black, align=left, anchor=west] at ($(o2.east)+(0.55,0.15)$) {cracking: add verified\\missing objects};
\end{tikzpicture}}
\vspace{-0.7em}
\caption{\textbf{From object vectors to an object database.} (a) Prior open-vocabulary 3D systems store one vector per object and return the object whose vector is most similar to the whole query phrase. (b) \name\ ingests a scan once into an object relation. \ovql\ evaluates each concept and relation of a query with calibrated probabilities, and objects that the stored relation misses are created at query time and kept for later queries.}
\label{fig:teaser}
\vspace{-1em}
\end{figure}
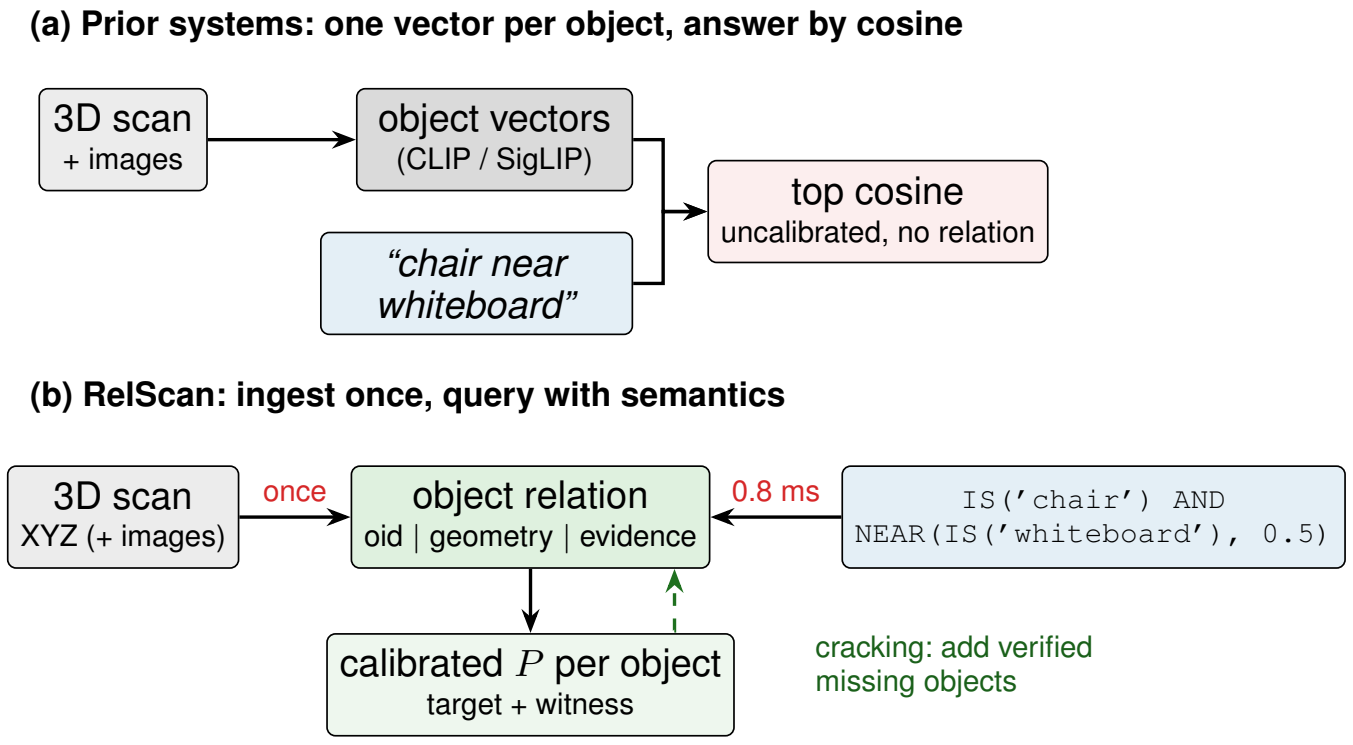

Open-vocabulary 3D methods have made fast progress on this. They store a vision-language feature per point~\cite{Peng2023OpenScene} or per object instance~\cite{openmask3d,takmaz2025search3d,deng2026ovimap}, and they answer a text query by its cosine similarity to these features, as shown in \textbf{Fig.~\ref{fig:teaser}}(a). This design works well for single nouns, but it has three limitations when the scan is used as a source of answers. First, a cosine similarity is not a probability: it cannot be thresholded in the same way for every word, and two scores cannot be combined. Second, relations are not represented: a query such as ``chair near whiteboard'' is embedded as one phrase, and the most similar object is often a whiteboard or the floor rather than a chair. Third, the stored data never improves: an object that the instance proposals missed stays missing, however often users ask for it.

We take a database view of this problem: a scan should be \emph{ingested once and queried many times}, and a query should be evaluated with clear semantics instead of matched as a whole. Our key insight is that the \emph{object}, not the point or the phrase, is the right unit for storage, for open-vocabulary evidence, and for answers. Objects are what users ask about, evidence averaged over a whole object is less noisy than per-point evidence, and relations are naturally defined between objects.

Based on this insight, we present \name, an open-vocabulary object database for 3D scans (\textbf{Fig.~\ref{fig:teaser}}(b)). \name\ ingests a scan with a promptable segmenter into an \textit{object relation}, with one tuple per object that holds its geometry and its evidence: a semantic token, mask-pooled 3D vision-language features, and, when posed images exist, multi-view image features. Open-vocabulary predicates such as \IS('chair') are defined as calibrated probabilities, and an open-vocabulary query language (\ovql) combines them with spatial (\NEAR, \ABOVE, \op{ON}) and boolean operators under tuple-independent semantics~\cite{suciu2011probabilistic}. Because automatic ingest misses some objects, we further introduce \textit{semantic cracking}: inspired by database cracking~\cite{idreos2007cracking}, a query that no stored object can answer creates the missing object, which is written back only if it passes a verification step. \textbf{Tab.~\ref{tab:capabilities}} summarizes how this differs from existing open-vocabulary 3D systems.

\begin{table}[t]
\caption{What open-vocabulary 3D systems store and answer. \pmark: partly (hierarchy only, learned edges, or through an LLM).}
\label{tab:capabilities}
\centering
\footnotesize
\setlength{\tabcolsep}{2.6pt}
\resizebox{\columnwidth}{!}{%
\begin{tabular}{@{}lcccccc@{}}
\toprule
method & \makecell{ingest\\input} & \makecell{stored\\unit} & \makecell{calibrated\\$P$} & \makecell{spatial /\\boolean} & \makecell{query-time\\refinement} & \makecell{multi-\\floor}\\
\midrule
OpenScene~\cite{Peng2023OpenScene} & points (+RGB) & point & \xmark & \xmark & \xmark & \xmark \\
OpenMask3D~\cite{openmask3d} & mesh + RGB-D & object & \xmark & \xmark & \xmark & \xmark \\
Search3D~\cite{takmaz2025search3d} & mesh + RGB-D & object, part & \xmark & \pmark & \xmark & \xmark \\
OVI-MAP~\cite{deng2026ovimap} & RGB-D stream & object & \xmark & \xmark & \xmark & \xmark \\
ConceptGraphs~\cite{conceptgraphs} & RGB-D & object & \xmark & \pmark & \xmark & \xmark \\
HOV-SG~\cite{werby2024hovsg} & RGB-D & floor, room, object & \xmark & \pmark & \xmark & \cmark \\
Open3DSG~\cite{koch2024open3dsg} & points + RGB & object, edge & \xmark & \pmark & \xmark & \xmark \\
\midrule
\name\ (ours) & XYZ (+RGB) & object & \cmark & \cmark & \cmark & \cmark \\
\bottomrule
\end{tabular}}
\vspace{-1em}
\end{table}

We evaluate \name\ on ten datasets, including an out-of-domain stress test on laser-scanned urban fa\c{c}ades. Under the exact protocol of the online mapping system OVI-MAP~\cite{deng2026ovimap}, \name\ is better than OVI-MAP on all five metrics on Replica and ScanNet, and from geometry alone it already gives higher strict instance AP on both. A re-run of the newest OVO-SLAM~\cite{martins2024ovoslam} is ahead on semantic segmentation but behind on strict instance AP. A controlled ablation shows that image evidence drives semantics and the promptable segmenter's masks drive strict AP. \ovql\ answers relational queries more accurately than embedding the whole phrase. Vector search with the same spatial predicates ranks about as well, so the gain comes from evaluating the query's structure, and what \ovql\ adds on top is a probability with low calibration error. A query takes 0.8~ms instead of 8.8~s for re-processing the scan, and spatial joins remain at a few milliseconds from one room to a campus of 1.2 million objects. In summary, our contributions are as follows:
\begin{itemize}
    \item An \textit{object relation} is introduced, materialized once per scan with optional image evidence, and extended to multi-floor buildings (Sec.~\ref{sec:datamodel}).

    \item Open-vocabulary predicates are assigned \textit{probabilistic semantics}, calibrated through competition with a background vocabulary, alongside the \ovql\ query language (Secs.~\ref{sec:semantics} and~\ref{sec:ovql}).

    \item An efficient query-processing framework is developed, comprising exact level-scoped spatial joins, a campus-scale pushdown join, and semantic cracking with admission control (Sec.~\ref{sec:ovql}).

    \item We extend the ingest pipeline with operators for object naming, text-prompted segmentation, negative-click correction, and phone-video-based scene ingestion (Sec.~\ref{sec:operators}).
\end{itemize}

The remainder of this paper is organized as follows. Section~\ref{sec:related} reviews related work, Sections~\ref{sec:datamodel} to \ref{sec:operators} present the proposed framework, Section~\ref{sec:experiments} reports the experimental evaluation, and Section~\ref{sec:conclusion} concludes the paper.
\section{Related Work}
\label{sec:related}

\noindent\textbf{Open-vocabulary 3D scene understanding.}
Existing methods differ mainly in the unit at which they store vision-language features. Point-level methods such as OpenScene~\cite{Peng2023OpenScene} and ConceptFusion~\cite{conceptfusion} give every point a CLIP~\cite{clip} feature. They are fine-grained, but storing these features is memory-intensive and they have no notion of instances. Object-centric methods first extract class-agnostic 3D masks and then compute one feature per mask from multi-view image crops: OpenMask3D~\cite{openmask3d} and Open3DIS~\cite{nguyen2024open3dis} use CLIP, and Search3D~\cite{takmaz2025search3d} uses SigLIP~\cite{zhai2023siglip} and adds a hierarchy of objects and parts. OVI-MAP~\cite{deng2026ovimap} and OVO-SLAM~\cite{martins2024ovoslam} build such an object map online from an RGB-D stream and select the views from which features are extracted. Details Matter~\cite{detailsmatter} combines 2D and 3D proposals with Alpha-CLIP and standardizes similarities per scene before thresholding, and feed-forward 3D encoders such as Chorus~\cite{chorus} distill several 2D teachers into one per-point embedding. All of these methods answer a query by the cosine similarity between a text embedding and the stored features. In 2D, SAM~3~\cite{sam3} returns every instance of a noun phrase and factors its score into presence and localization, and argues that ranked AP hides whether a concept is present at all; we return to this question in Sec.~\ref{sec:limitations}. \name\ also stores objects, but it gives open-vocabulary predicates calibrated probabilities, composes them into relational queries, and refines the stored objects under a query workload. It requires no images, and uses them when they exist.

\vspace{0.3em}
\noindent\textbf{3D scene graphs.}
Scene graphs add structure on top of objects. ConceptGraphs~\cite{conceptgraphs} builds an object graph with captions and uses an LLM to reason over it, Beyond Bare Queries~\cite{bbq} builds metric and semantic edges between the objects that an LLM selects and lets it pick a single referent, Open3DSG~\cite{koch2024open3dsg} predicts open-vocabulary relation labels as graph edges, and HOV-SG~\cite{werby2024hovsg} organizes floors, rooms, and objects into a hierarchy for language-grounded navigation. HouseLayout3D~\cite{bieri2025houselayout3d} provides layout annotations of multi-floor buildings. These works decide \emph{which} relations to store. \name\ instead evaluates spatial relations at query time from stored geometry, so any concept can be combined with any relation, and we use the HouseLayout3D buildings to study spatial joins across rooms and floors.
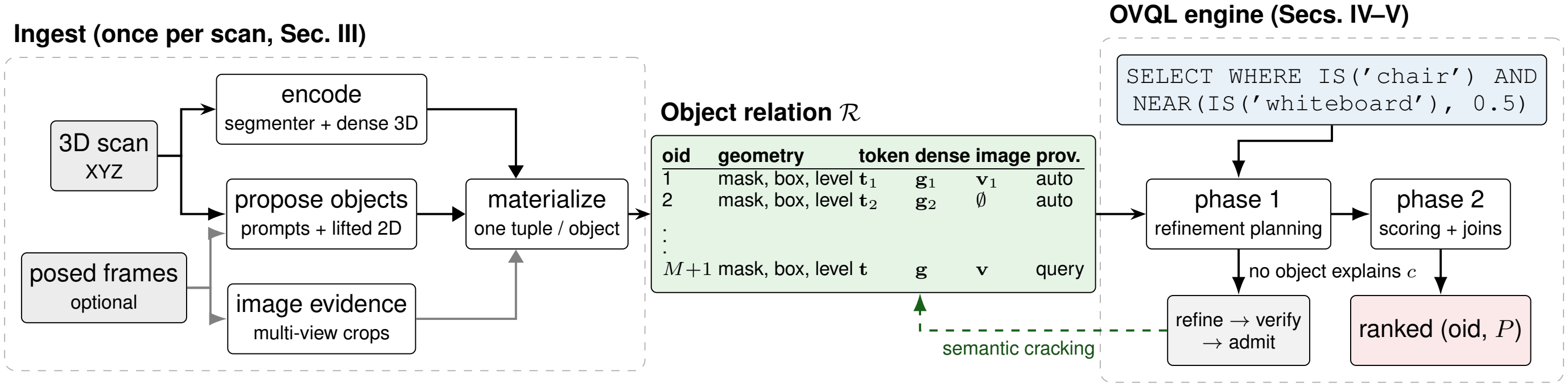
\begin{figure*}[t]
\centering
\resizebox{\textwidth}{!}{%
\begin{tikzpicture}[
  font=\sffamily\small,
  box/.style={draw, rounded corners=2pt, minimum height=0.9cm, align=center, inner sep=3pt, fill=white},
  stage/.style={draw=gray!60, dashed, rounded corners=4pt, inner sep=6pt},
  arr/.style={-{Stealth[length=2mm]}, thick},
  ttl/.style={font=\sffamily\small\bfseries, anchor=south west},
]
\node[box, fill=gray!15] (scan) at (0,0.4) {3D scan\\{\scriptsize XYZ}};
\node[box, fill=gray!15] (frames) at (0,-1.3) {posed frames\\{\scriptsize optional}};
\node[box] (enc) at (2.8,1.0) {encode\\{\scriptsize segmenter + dense 3D}};
\node[box] (prop) at (2.8,-0.35) {propose objects\\{\scriptsize prompts + lifted 2D}};
\node[box] (imgv) at (2.8,-1.7) {image evidence\\{\scriptsize multi-view crops}};
\node[box] (mat) at (5.7,-0.35) {materialize\\{\scriptsize one tuple / object}};
\draw[arr] (scan.east) -- ++(0.3,0) |- (enc.west);
\draw[arr, arrows=-Latex] (scan.east) -- ++(0.3,0) |- (prop.west);
\draw[arr, gray, arrows=-Latex] (frames.east) -- ++(0.3,0) |- (imgv.west);
\draw[arr, gray, arrows=-Latex] (frames.east) -- ++(0.3,0) |- ($(prop.west)+(0,-0.25)$);
\draw[arr, arrows=-Triangle] (enc.east) -| ($(mat.north)+(-0.4,0)$);
\draw[arr, arrows=-Triangle] (prop.east) -- (mat.west);
\draw[arr, gray, arrows=-Triangle] (imgv.east) -| ($(mat.south)+(-0.4,0)$);
\begin{scope}[on background layer]
\node[stage, fit=(scan)(frames)(enc)(prop)(imgv)(mat)] (ing) {};
\end{scope}
\node[ttl] at (ing.north west) {Ingest (once per scan, Sec.~III)};

\node[draw, fill=cdb!12, rounded corners=2pt, align=left, inner sep=4pt, font=\sffamily\scriptsize] (rel) at (9.9,-0.35) {%
\begin{tabular}{@{}l@{\;}l@{\;}l@{\;}l@{\;}l@{\;}l@{}}
\textbf{oid} & \textbf{geometry} & \textbf{token} & \textbf{dense} & \textbf{image} & \textbf{prov.}\\\hline
1 & mask, box, level & $\tok_1$ & $\pool_1$ & $\img_1$ & auto\\
2 & mask, box, level & $\tok_2$ & $\pool_2$ & $\emptyset$ & auto\\
$\vdots$ & & & & & \\
$M{+}1$ & mask, box, level & $\tok$ & $\pool$ & $\img$ & query\\
\end{tabular}};
\node[ttl] at (rel.north west) {Object relation $\R$};
\draw[arr] (mat) -- (rel);

\node[box, fill=cdec!10] (qry) at (15.8,1.25) {\texttt{SELECT WHERE IS('chair') AND}\\\texttt{NEAR(IS('whiteboard'), 0.5)}};
\node[box] (p1) at (14.6,-0.35) {phase 1\\{\scriptsize refinement planning}};
\node[box] (p2) at (17.2,-0.35) {phase 2\\{\scriptsize scoring + joins}};
\node[box, fill=cours!10] (res) at (17.2,-1.85) {ranked (oid, $P$)};
\node[box, fill=gray!10, font=\sffamily\scriptsize] (ref) at (14.6,-1.85) {refine $\rightarrow$ verify\\$\rightarrow$ admit};
\draw[arr, arrows=-Latex] (qry.south) -- ++(0,-0.2) -| (p1.north);
\draw[arr, arrows=-Latex] (p1) -- (p2);
\draw[arr, arrows=-Latex] (p2) -- (res);
\draw[arr, arrows=-Latex] (p1) -- node[right, font=\sffamily\scriptsize]{no object explains $c$} (ref);
\draw[arr, dashed, cdb!60!black, arrows=-Latex] (ref.west) -| node[pos=0.3, below, font=\sffamily\scriptsize, text=cdb!50!black]{semantic cracking} ($(rel.south)+(0.6,0)$);
\draw[arr] (rel.east) -- (p1.west);
\begin{scope}[on background layer]
\node[stage, fit=(qry)(p1)(p2)(res)(ref)] (eng) {};
\end{scope}
\node[ttl] at (eng.north west) {\ovql\ engine (Secs.~IV--V)};
\end{tikzpicture}}
\vspace{-1.6em}
\caption{\textbf{Overview of \name.} A scan is ingested once: it is encoded, objects are proposed, and one tuple per object is materialized with its geometry and three kinds of evidence, a semantic token $\tok$, mask-pooled dense 3D features $\pool$, and multi-view image features $\img$ when posed frames exist. An \ovql\ query runs in two phases. Phase~1 checks whether the stored objects explain every concept of the query; if not, a refinement operator creates the missing object, and it is written back only after verification (semantic cracking). Phase~2 scores all objects with calibrated probabilities, evaluates spatial joins, and returns a ranked list.}
\label{fig:overview}
\vspace{-1em}
\end{figure*}

\vspace{0.3em}
\noindent\textbf{Promptable 3D segmentation.}
Since SAM~\cite{SAM} made promptable segmentation popular in 2D, several works bring it to point clouds. AGILE3D~\cite{AGILE3D} and Point-SAM~\cite{POINT-SAM} segment indoor objects from clicks, and Interactive4D~\cite{interactive4D} works on outdoor LiDAR. SNAP~\cite{snap} trains one model across indoor, outdoor, and aerial domains and supports both clicks and text, which makes it a good object extractor for many types of scans. However, it accepts positive clicks only, and its text head is limited to the class names of its training sets. We use SNAP as the ingest segmenter of \name\ and extend it with open-vocabulary evidence and negative clicks.

\vspace{0.3em}
\noindent\textbf{Queries over unstructured data.}
Video analytics systems such as NoScope~\cite{kang2017noscope}, BlazeIt~\cite{kang2019blazeit}, and Focus~\cite{hsieh2018focus} reduce the cost of neural network queries over video with cheap filters and ingest-time indexes, and probabilistic predicates~\cite{lu2018probabilistic} skip inputs that cannot satisfy a query. Recent systems expose LLMs as declarative semantic operators~\cite{patel2024lotus,liu2025palimpzest}, and vector databases~\cite{wang2021milvus} index embeddings for similarity search. Spatial indexes and joins~\cite{guttman1984rtree,brinkhoff1993spatialjoin} handle geometry without semantics. Probabilistic databases~\cite{dalvi2007efficient,suciu2011probabilistic} attach probabilities to tuples, and database cracking~\cite{idreos2007cracking,halim2012stochastic} builds an index as a side effect of queries. \name\ combines these ideas for 3D scans: its tuples are objects with open-vocabulary evidence, its predicates are probabilistic, and cracking is applied to semantics instead of to an index.

\section{Data Model}
\label{sec:datamodel}

\name\ represents a scan as a relation of objects. \textbf{Fig.~\ref{fig:overview}} gives an overview: ingest populates the relation once, and the \ovql\ engine answers queries on it.

\subsection{The Object Relation}
\label{sec:relation}
A scan $S$ is a set of 3D points, which we voxelize into $N$ voxels. Ingesting $S$ produces the relation
\begin{equation}
\R(\underline{oid},\, V,\, b^{\min},\, b^{\max},\, s,\, \tok,\, \pool,\, \img,\, \pi,\, r,\, \ell),
\label{eq:relation}
\end{equation}
with one tuple per object $o$ and the attributes of \textbf{Tab.~\ref{tab:schema}}. $V_o$ is the object mask as a sorted list of voxel ids. The box $(b^{\min}_o, b^{\max}_o)$ is used by spatial predicates, and $s_o$ is the mask quality predicted by the segmenter. The object carries three kinds of evidence. The \emph{semantic token} $\tok_o$ is the segmenter's own prediction of what the object is, in CLIP space. The \emph{dense evidence} $\pool_o$ is what distilled 3D vision-language features~\cite{Peng2023OpenScene} say about the object. The \emph{image evidence} $\img_o$ is what multi-view image crops say about it, and it is empty ($\emptyset$) when the scan has no posed frames. $\pi_o$ records the provenance of the tuple, \texttt{auto} for ingest or \texttt{query:<text>} for objects created by semantic cracking. $r_o$ and $\ell_o$ are the room and the floor level of the object when several scans form one building. A side table $\textsc{Cracked}: \text{text} \rightarrow oid \cup \{\bot\}$ records which concepts have already triggered a refinement, including failed ones.

\begin{table}[t]
\caption{Attributes of the object relation $\R$.}
\label{tab:schema}
\centering
\footnotesize
\setlength{\tabcolsep}{4pt}
\begin{tabular}{@{}lll@{}}
\toprule
attribute & type & meaning \\
\midrule
$V_o$ & sorted voxel ids & object mask \\
$b^{\min}_o, b^{\max}_o$ & $2\times3$ floats & bounding box \\
$s_o$ & float & predicted mask quality \\
$\tok_o$ & $\mathbb{R}^{512}$ & semantic token of the segmenter \\
$\pool_o$ & $\mathbb{R}^{512/768}$ or $\emptyset$ & mask-pooled dense 3D evidence \\
$\img_o$ & $\mathbb{R}^{1152}$ or $\emptyset$ & multi-view image evidence (SigLIP-so400m) \\
$\pi_o$ & string & provenance (\texttt{auto} or \texttt{query:<text>}) \\
$r_o, \ell_o$ & int, int & room and floor level in a building \\
\bottomrule
\end{tabular}
\vspace{-1em}
\end{table}

\vspace{0.3em}
\noindent\textbf{Why objects and not points?} Point-level features answer ``where does chair-ness appear''; users ask ``which objects are chairs''. Storing objects gives (i) instance-level answers, (ii) far less data, with 1.98~MB per S3DIS room vs.\ 13.3~MB of raw coordinates, and (iii) better semantics, because evidence pooled over a whole object averages out per-point noise (Sec.~\ref{sec:exp_operators}).

\subsection{Populating the Relation}
\label{sec:ingest}
\begin{figure*}[t]
\centering
\setlength{\tabcolsep}{1pt}
\newcommand{\stg}[1]{\includegraphics[height=2.45cm]{figures/stages/#1}}
\resizebox{\textwidth}{!}{%
\begin{tabular}{ccccccc}
\stg{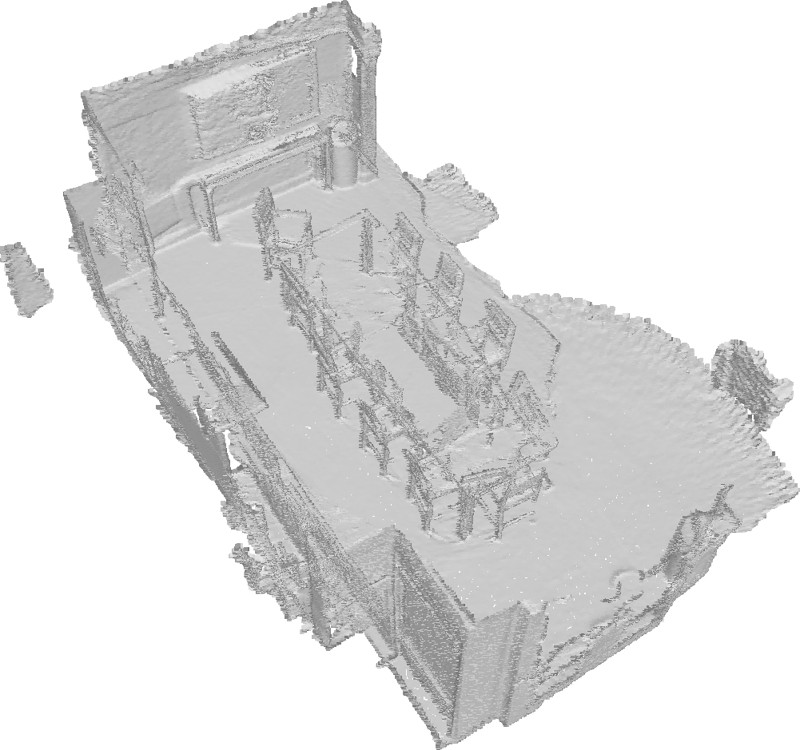} &
\stg{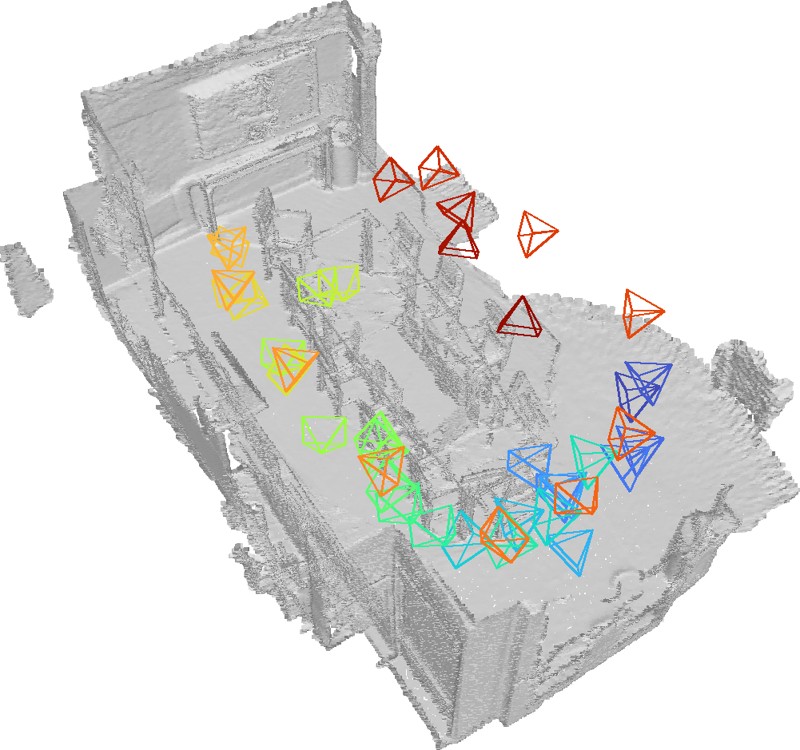} &
\stg{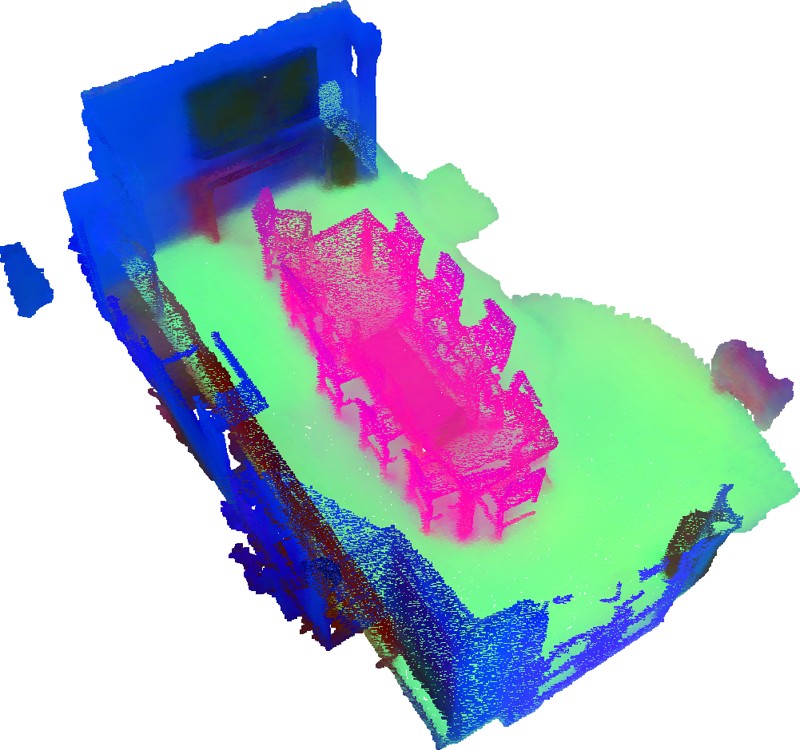} &
\stg{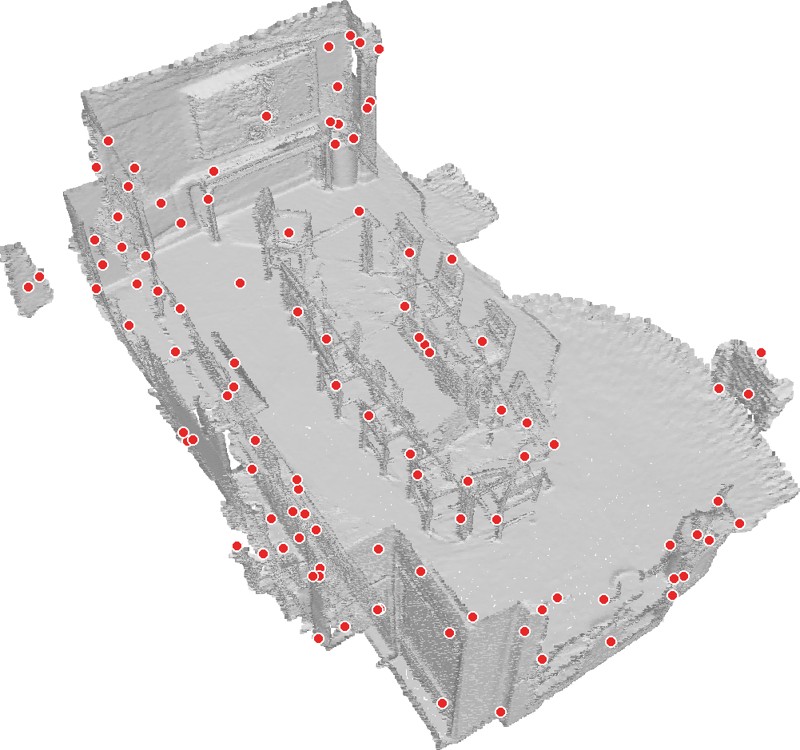} &
\stg{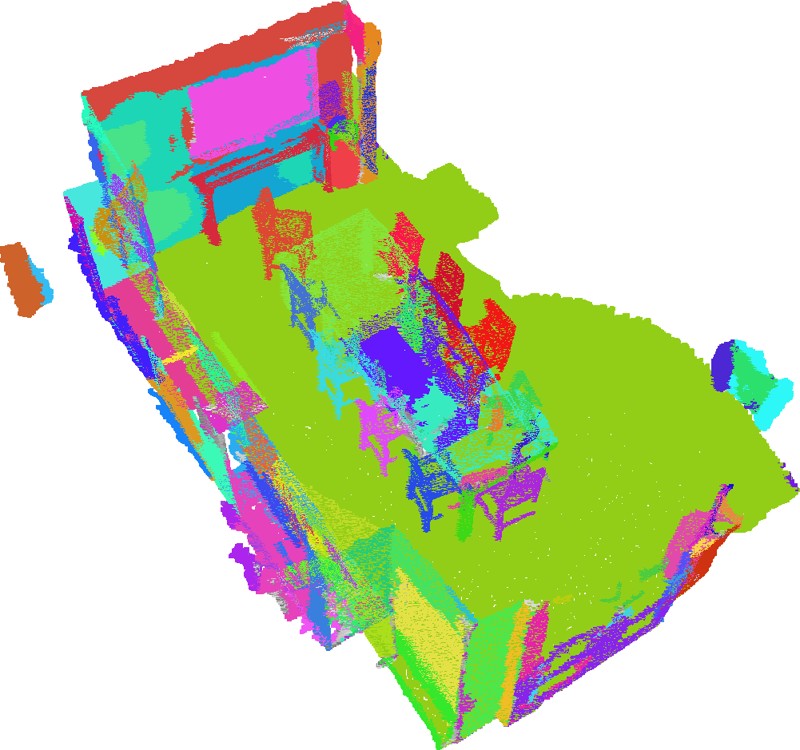} &
\begin{tabular}[b]{@{}c@{}}\includegraphics[height=1.2cm]{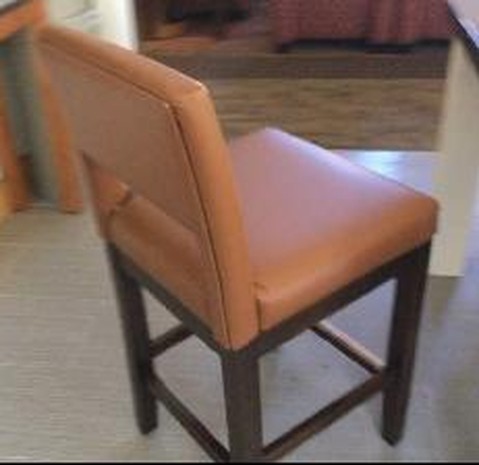}\\[1pt]\includegraphics[height=1.2cm]{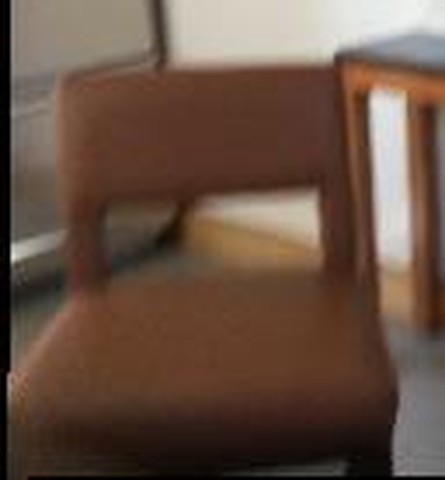}\,\includegraphics[height=1.2cm]{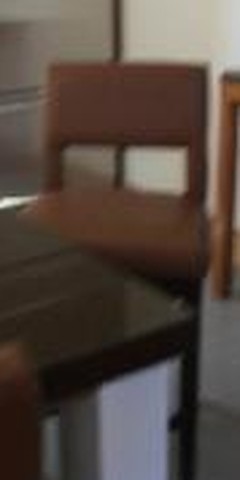}\end{tabular} &
\stg{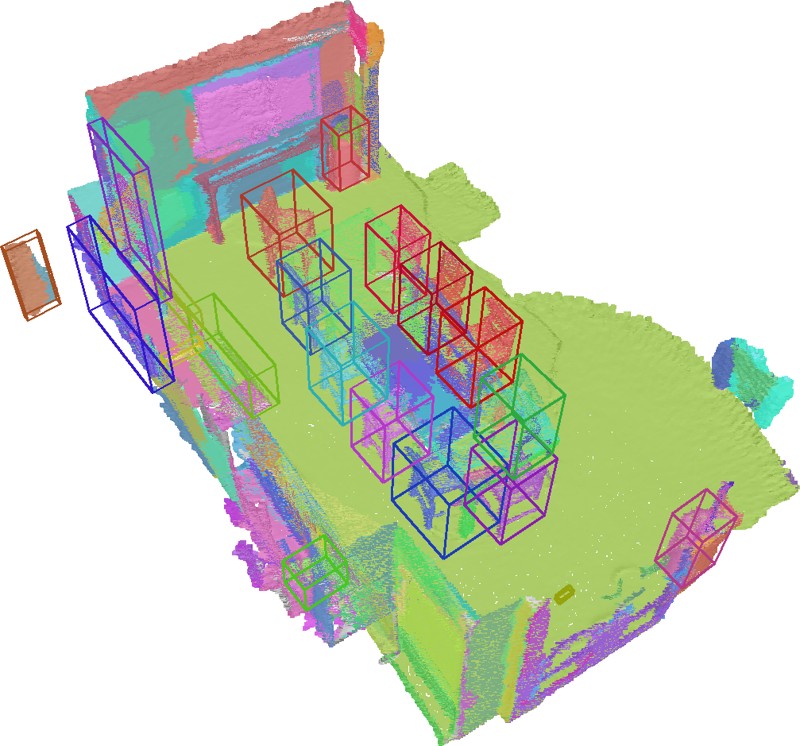} \\
\footnotesize (a) scan, XYZ & \footnotesize (b) posed frames & \footnotesize (c) dense 3D features & \footnotesize (d) prompts & \footnotesize (e) proposals & \footnotesize (f) image crops & \footnotesize (g) object relation\\
\end{tabular}}
\vspace{-0.6em}
\caption{\textbf{Ingest, step by step,} on a ScanNet scene. (a)~The input is the point cloud alone; (b)~posed RGB frames are optional, and each frustum is one camera. (c)~Dense 3D vision-language features, shown by their first three principal components: chairs and the table already separate from the floor and walls. (d)~Coarse-to-fine prompts (red) are placed only where no mask covers the scan yet. (e)~The resulting proposals, one color per object. (f)~Image crops of the most probable chair from its best views, which form its image evidence. (g)~The materialized relation: every object is a tuple with its mask, its box (shown for the 20 most confident furniture objects), and its evidence.}
\label{fig:ingest}
\vspace{-1em}
\end{figure*}

Ingest uses a promptable segmenter $\Fseg$ that takes a scan and a set of click prompts and returns per-voxel mask logits $z_i$, a predicted mask quality $s$, and a semantic token $\tok$. A distilled 3D vision-language model gives a dense feature $\dense_i$ for every voxel. Ingest has three steps (\textbf{Fig.~\ref{fig:ingest}}).

\vspace{0.2em}
\noindent\textbf{Encode.} The scan is encoded once by $\Fseg$ and by the dense model, and every later operator reuses these features.

\vspace{0.2em}
\noindent\textbf{Propose.} Objects are proposed without user input by prompting $\Fseg$ on a coarse-to-fine grid: the scan is prompted at coarse voxel centers, and finer prompts are added only where no mask covers the scan yet. We keep masks with predicted quality $s>0.3$, stability $>0.5$, and at least 30 voxels, and remove duplicates with mask non-maximum suppression. Some objects, such as windows, pictures, and vents, cannot be separated from walls by geometry alone. When posed frames exist, we therefore also \emph{lift 2D proposals}: SAM~\cite{SAM} masks of the frames are projected onto the scan, associated across frames by voxel overlap, and kept if they are seen in at least two views and are not already covered by a 3D proposal (IoU $\le 0.5$).

\vspace{0.2em}
\noindent\textbf{Materialize.} Each proposal becomes one tuple. Its mask gives $V_o$ and the box, and $\Fseg$ gives $s_o$ and $\tok_o$. The dense evidence is a soft average of dense features over the mask,
\begin{equation}
\pool_o = \frac{\sum_{i} w_{o,i}\, \dense_i}{\big\|\sum_{i} w_{o,i}\, \dense_i\big\|_2}, \qquad w_{o,i} = \mathbf{1}[z_{o,i}>0]\,\sigma(z_{o,i}),
\label{eq:pool}
\end{equation}
where $\sigma$ is the sigmoid, so confident interior voxels count more than boundary voxels. For the image evidence, we project the object into every frame with a depth test for occlusion, select the five frames with the most visible points, crop each at three scales around the projected object, and average the SigLIP~\cite{zhai2023siglip} embeddings of the 15 crops.

\subsection{Buildings}
\label{sec:building}
A building is the union of its room relations, with every tuple tagged by its room $r_o$ and floor level $\ell_o$. Levels are found without training from the floor heights of the rooms: rooms are sorted by floor height, and a gap above 1.2~m starts a new level. Rooms and levels define the partitions of the spatial joins in Sec.~\ref{sec:join}.

\section{Open-Vocabulary Semantics}
\label{sec:semantics}

A query predicate \IS($c$) should return, for every object $o$, a number in $[0,1]$ that behaves like a probability, so that answers can be thresholded, ranked, and combined with other predicates. A raw cosine similarity between $o$ and the word $c$ is not such a number. Its scale differs from word to word, and it has no notion of alternatives: an object can be similar to ``chair'' and still be much more similar to ``sofa''.

We therefore define \IS($c$) by \emph{competition against a background vocabulary} $B$. The query word competes with the background words over the candidate labels $L=\{c\}\cup B\setminus\{c\}$, and the probability of $c$ is a softmax over $L$. The background decides how well the probabilities are calibrated: with a single word (``object'') almost every object matches every query. We use the training vocabulary of the segmenter, 234 indoor and outdoor class names, as $B$. It is fixed in advance and does not depend on the dataset, and it gives an expected calibration error below 0.025 on all five datasets that we test, measured over objects and the classes present in their scene (Sec.~\ref{sec:exp_semantics}). The workload and latency experiments of Sec.~\ref{sec:exp_systems} and Tab.~\ref{tab:queries} use the engine's lighter four-word background; with the 234-word background, \IS-query AP changes by at most 1.3 points.

\subsection{Three Experts}
\label{sec:experts}
Each type of evidence gives a distribution over $L$. Let $\clip(\ell)$ be the normalized text embedding of label $\ell$ and $\tau=0.01$ a temperature.

\vspace{0.2em}
\noindent\textbf{Dense expert.} The pooled evidence is compared with each label, embedded with the template ``a \{$\ell$\} in a scene'':
\begin{equation}
\pdense(\ell \mid o) = \softmax_{\ell \in L}\big(\langle \pool_o, \clip(\ell)\rangle / \tau\big).
\label{eq:dense}
\end{equation}

\noindent\textbf{Segmenter expert.} The semantic token $\tok_o$ is compared in the same way with the template ``segment \{$\ell$\}'', which gives $p_{\text{dir}}(\ell \mid o)$.

\vspace{0.2em}
\noindent\textbf{Image expert.} The image evidence $\img_o$ is compared with SigLIP text embeddings, which gives $\pimg(\ell \mid o)$.

\vspace{0.2em}
\noindent\textbf{Product of experts.} The experts fail in different ways. The dense expert bleeds across neighboring objects, since its features are predicted per point. The segmenter expert separates objects well but is confidently wrong on words that it never saw in training. The image expert recognizes objects well but is noisy for small or occluded objects. We fuse them as a product of experts~\cite{hinton2002poe}, \ie a weighted geometric mean that is renormalized over $L$:
\begin{equation}
p(\ell \mid o) \propto \pdense^{\,\alpha(1-\omega)}\; \pseg^{\,(1-\alpha)(1-\omega)}\; \pimg^{\,\omega},
\label{eq:poe}
\end{equation}
where all terms are conditioned on $o$, $\alpha=0.7$ splits the weight between the two 3D experts, and $\omega$ is the weight of the image expert ($\omega=0$ for scans without frames). An expert whose evidence is missing contributes a uniform term. We define $P(\IS(c) \mid o) = p(c \mid o)$. The product is high only when the experts agree, which suppresses the typical failure of each. \textbf{Fig.~\ref{fig:semantics}}(a) shows the result for \IS('chair').

\newcommand{\lgd}[2]{\textcolor[rgb]{#1}{\rule{0.6em}{0.6em}}\,#2}
\begin{figure}[t]
\centering
\setlength{\tabcolsep}{2pt}
\begin{tabular}{cc}
\includegraphics[width=0.47\columnwidth]{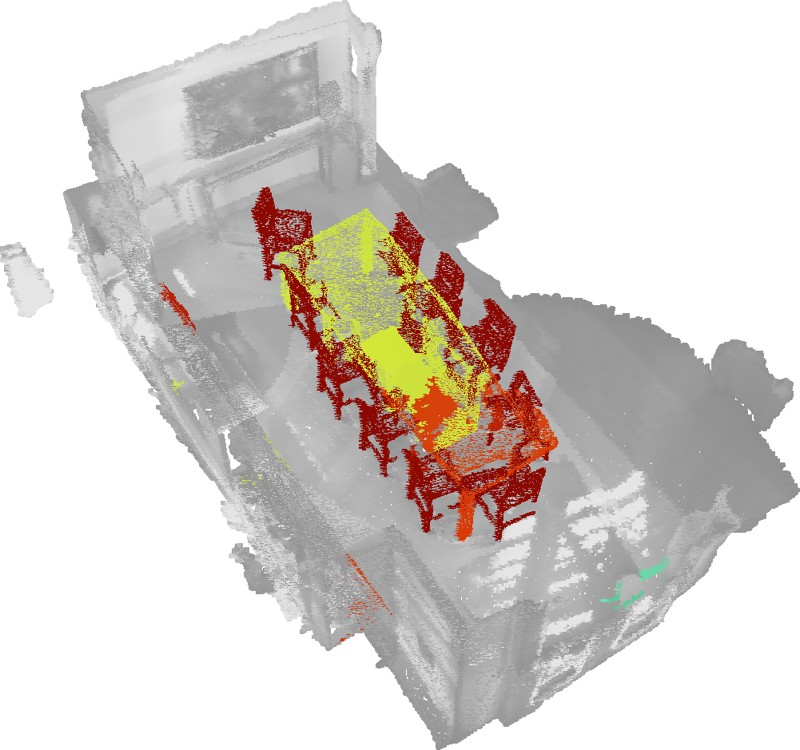} &
\includegraphics[width=0.47\columnwidth]{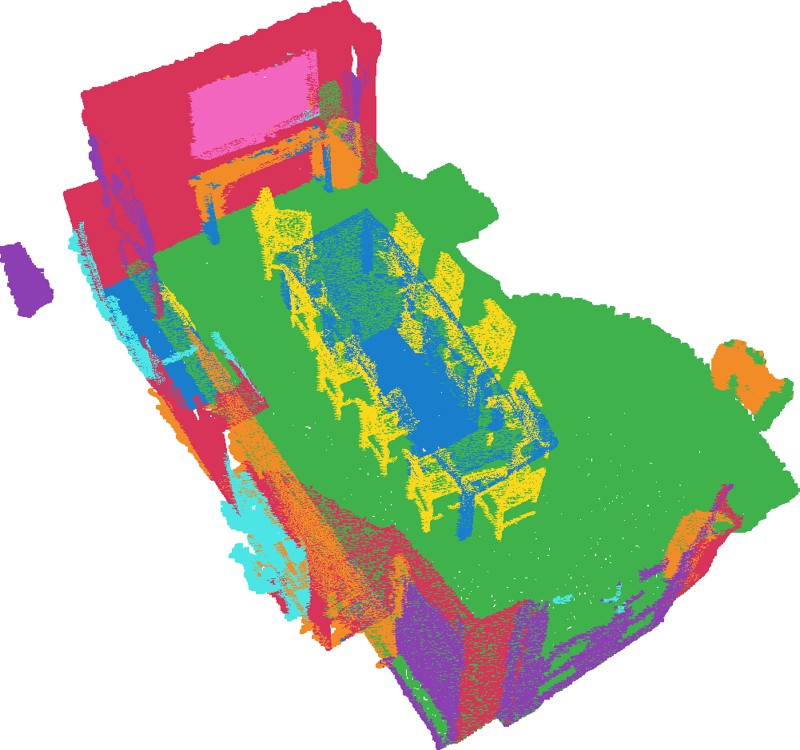} \\
\footnotesize (a) $P(\IS(\text{chair}) \mid o)$ & \footnotesize (b) objects to points\\
\end{tabular}
\vspace{-0.6em}
\caption{\textbf{Open-vocabulary semantics on the stored objects.} (a)~The calibrated probability of \IS('chair') for every object, from low (gray) to high (red); the chairs are the most probable objects, the table between them receives a lower probability, and walls and floor stay gray. (b)~A typed class list labels every point through the object vote of Sec.~\ref{sec:composite}: \lgd{0.85,0.2,0.35}{wall}, \lgd{0.25,0.7,0.3}{floor}, \lgd{0.98,0.85,0.1}{chair}, \lgd{0.1,0.5,0.8}{table}, \lgd{0.95,0.55,0.15}{cabinet}, \lgd{0.55,0.25,0.7}{door}, \lgd{0.3,0.9,0.9}{window}, \lgd{0.95,0.4,0.75}{picture}.}
\label{fig:semantics}
\vspace{-1em}
\end{figure}

\subsection{Vocabulary Relay}
\label{sec:relay}
For a word outside the training vocabulary $A$ of the segmenter, \eg \textit{whiteboard}, the direct similarity $\langle \tok_o, \clip(c)\rangle$ is unreliable. The relay instead routes the query through the known classes. It first asks which known class the object is, and then asks how similar each known class is to the query word:
\begin{equation}
\prel(\ell \mid o) = \softmax_{\ell\in L}\Big(\tfrac{1}{\tau} \sum_{a\in A} q(a \mid o)\, \langle \clip(a), \clip(\ell)\rangle\Big),
\label{eq:relay}
\end{equation}
where $q(a \mid o)=\softmax_{a\in A}\big(\langle \tok_o,\clip(a)\rangle/\tau_r\big)$ and $\tau_r=0.05$. The segmenter expert in Eq.~\eqref{eq:poe} is $\pseg = p_{\text{dir}}^{1-\rho}\, \prel^{\rho}$ with $\rho=0.8$.

\subsection{Composite Predicates}
\label{sec:composite}
As in probabilistic databases~\cite{suciu2011probabilistic}, we treat predicates on different concepts or different objects as independent (tuple independence):
\begin{align}
P(\varphi \wedge \psi) &= P(\varphi)\,P(\psi), \qquad P(\neg\varphi) = 1 - P(\varphi), \nonumber\\
P(\varphi \vee \psi) &= 1 - \big(1-P(\varphi)\big)\big(1-P(\psi)\big).
\label{eq:bool}
\end{align}
Spatial predicates are existential: \NEAR($\varphi, d$) holds for $o$ if \emph{some other} object within distance $d$ satisfies $\varphi$, and we score it by the most probable witness,
\begin{equation}
P(\NEAR(\varphi,d) \mid o) = \max_{o' \neq o,\; \text{gap}(o,o') \le d} P(\varphi \mid o'),
\label{eq:near}
\end{equation}
where gap$(o,o')$ is the distance between the two boxes. \ABOVE, \op{BELOW}, and \op{ON} replace the distance test with a test on the overlap of the two footprints in the $xy$-plane and the vertical order of the boxes. Independence is an assumption; for example, a chair and its seat are not independent. In Sec.~\ref{sec:exp_semantics}, we show that replacing the maximum with noisy-OR or a clipped count changes AP50 by at most 0.6.

\vspace{0.3em}
\noindent\textbf{From objects to points.} For semantic segmentation, each voxel takes a vote of the objects that cover it, weighted by the soft mask and the object confidence, $w_{o,i}s_o$ with $w_{o,i}$ from Eq.~\eqref{eq:pool}, and blends it with the per-voxel dense prediction with weight $\beta=0.3$. Voxels that no object covers use the dense prediction only (\textbf{Fig.~\ref{fig:semantics}}(b)).

\section{OVQL: Query Language and Processing}
\label{sec:ovql}

\subsection{Syntax}
\label{sec:syntax}
\ovql\ is a small selection language over the object relation:
\begin{lstlisting}
SELECT [WHERE <expr>] [LIMIT <k>]
       [THRESHOLD <p>]
expr   := term (OR term)*
term   := factor (AND factor)*
factor := NOT factor | '(' expr ')' | pred
pred   := IS('<text>') | NEAR(<expr>, <meters>)
        | ABOVE(<expr>) | BELOW(<expr>) | ON(<expr>)
        | CONTAINS(<x>, <y>, <z>)
\end{lstlisting}
Any text is allowed inside \IS, and spatial predicates take a full expression as argument, so they nest. For example:
\begin{lstlisting}
SELECT WHERE IS('chair')
       AND NEAR(IS('whiteboard'), 0.5)
SELECT WHERE IS('monitor') AND NOT ON(IS('desk'))
SELECT WHERE IS('chair') AND IS('made of wood')
\end{lstlisting}
The result is a list of (\textit{oid}, $P$) pairs, ranked by $P\cdot s_o^{\gamma}$ with $\gamma=1$, so that confident masks rank first among equally probable objects.

\subsection{Two-Phase Plan}
\label{sec:plan}
\begin{figure}[t]
\centering
\setlength{\tabcolsep}{2pt}
\begin{tabular}{cc}
\includegraphics[width=0.47\columnwidth]{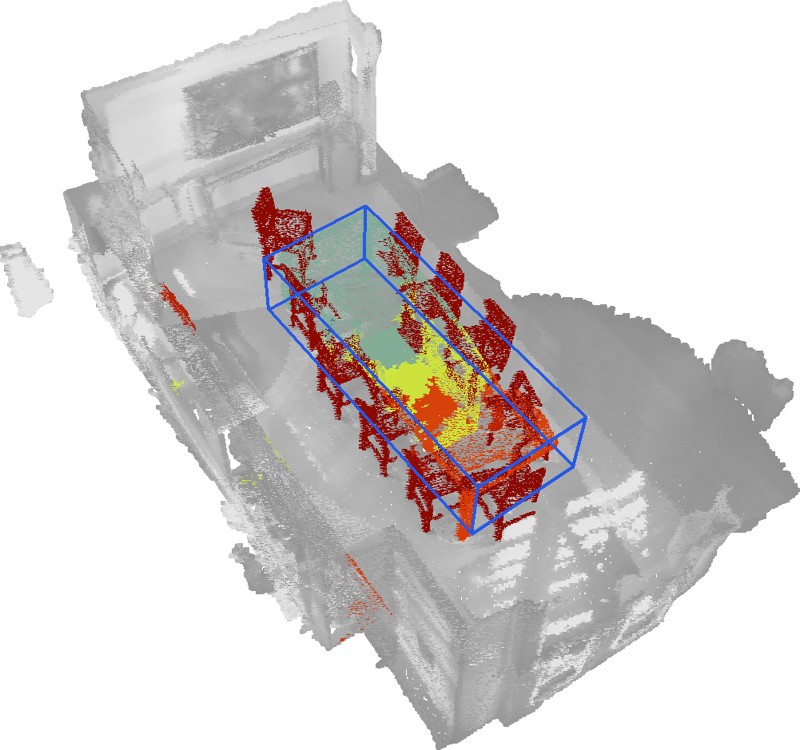} &
\includegraphics[width=0.47\columnwidth]{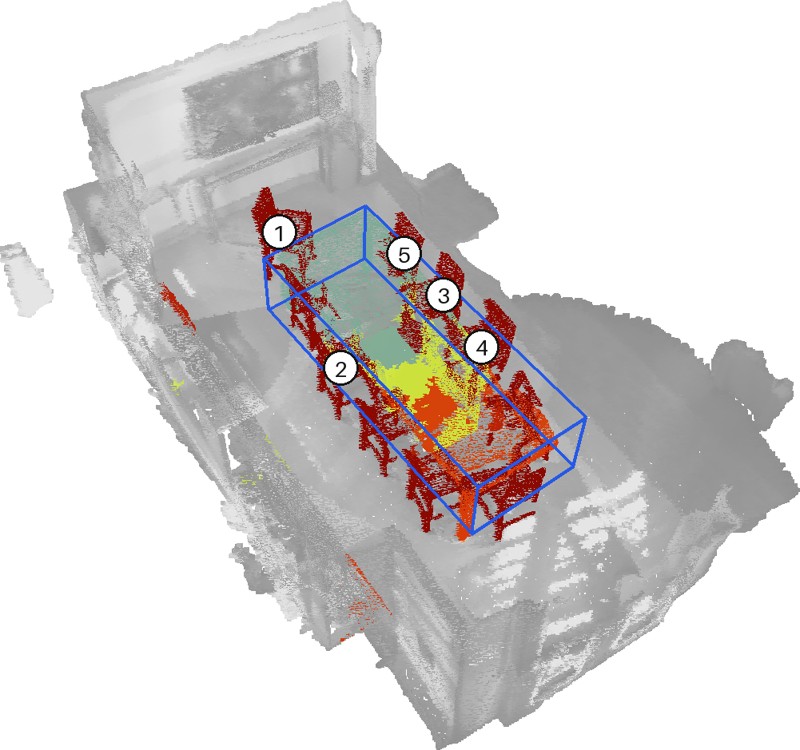} \\
\footnotesize (a) scored answers + witness & \footnotesize (b) top-5 ranked answers\\
\end{tabular}
\vspace{-0.6em}
\caption{\textbf{A relational query,} \IS('chair') \op{AND} \NEAR(\IS('table'), 0.5). (a)~Phase~2 scores every object (gray to red); the most probable table, in blue with its box, is the witness that satisfies \NEAR\ for the chairs around it. (b)~The five highest-ranked answers are chairs at the table.}
\label{fig:query}
\vspace{-1em}
\end{figure}

\textbf{Alg.~\ref{alg:plan}} shows how a query is processed. In \textit{phase~1} (refinement planning), the engine walks the parse tree and checks every concept $c$ of an \IS\ leaf that is not yet in $\textsc{Cracked}$. If no stored object explains $c$, \ie $\max_o P(\IS(c)\mid o) < \theta$ with $\theta=0.3$, the engine calls a refinement operator (Sec.~\ref{sec:cracking}). In \textit{phase~2} (scoring), the engine evaluates the tree bottom-up over the possibly extended relation. Each node returns a vector of probabilities over all objects, so Eqs.~\eqref{eq:bool} and~\eqref{eq:near} become vectorized tensor operations, and spatial predicates are evaluated by the joins of Sec.~\ref{sec:join}. Separating the two phases matters: refining \emph{during} scoring would change the size of the relation in the middle of an expression. \textbf{Fig.~\ref{fig:query}} shows phase~2 for the first example query.

\begin{algorithm}[t]
\caption{Two-phase \ovql\ query processing}
\label{alg:plan}
\footnotesize
\begin{algorithmic}[1]
\Require query tree $Q$, relation $\R$, table $\textsc{Cracked}$, trigger $\theta$
\Ensure ranked list of $(oid, P)$
\For{each leaf \IS($c$) in $Q$ with $c \notin \textsc{Cracked}$} \Comment{phase 1}
  \If{$\max_{o\in\R} P(\IS(c)\mid o) < \theta$}
    \State $o^* \gets \textsc{Refine}(c)$ \Comment{text decoder or click oracle}
    \If{$o^*$ overlaps some $o \in \R$ with IoU $> 0.5$}
      \State $o^* \gets o$ \Comment{deduplicate}
    \ElsIf{$s_{o^*} \ge 0.3$ \textbf{and} $P(\IS(c)\mid o^*) \ge \theta$}
      \State $\R \gets \R \cup \{o^*\}$, $\pi_{o^*} \gets$ \texttt{query:}$c$ \Comment{admit}
    \Else
      \State $o^* \gets \bot$ \Comment{reject; negative cache}
    \EndIf
    \State $\textsc{Cracked}[c] \gets o^*$
  \EndIf
\EndFor
\State $\mathbf{p} \gets \textsc{Score}(Q, \R)$ \Comment{phase 2, Eqs.~\eqref{eq:poe}--\eqref{eq:near}}
\State \Return top-$k$ of $\{(o, \mathbf{p}_o) : \mathbf{p}_o \ge p_{\min}\}$ ranked by $\mathbf{p}_o s_o^{\gamma}$
\end{algorithmic}
\end{algorithm}

\subsection{Spatial Joins}
\label{sec:join}
A spatial predicate relates every pair of objects, so a direct evaluation builds an $M\times M$ relation over all $M$ objects. Within one room this is cheap, but a building has thousands of objects and a campus millions. We use two joins.

\vspace{0.2em}
\noindent\textbf{Partitioned join.} A natural choice is to evaluate spatial predicates inside each room only. This is wrong in practice: many buildings are open-plan, and a chair and a whiteboard in neighboring rooms can be 30~cm apart. On the other hand, evaluating \ABOVE\ over the whole building is also wrong, since a lamp would be ``above'' a table one floor below. We therefore partition differently for the two kinds of predicate. \NEAR\ is evaluated per room with a \emph{halo}: the block of room $r$ contains the objects of $r$ as subjects and, as candidate witnesses, all objects whose box intersects the box of $r$ dilated by $h$. \ABOVE, \op{BELOW}, and \op{ON} are evaluated per floor level.
\begin{proposition}
If $h \ge d$, the halo join returns exactly the answers of the unpartitioned join for \NEAR($\cdot, d$).
\end{proposition}
\begin{proof}
If gap$(o,o') \le d$, the box of $o'$ intersects the box of $o$ dilated by $d$. This box lies inside the box of room$(o)$ dilated by $d \le h$, so $o'$ is in the halo block of room$(o)$.
\end{proof}
\noindent All blocks are padded to the largest block size $P_{\max}$ and evaluated as one batched $R\times P_{\max}\times P_{\max}$ tensor operation, without a loop over rooms.

\vspace{0.2em}
\noindent\textbf{Pushdown join.} At campus scale, the padded join needs memory that grows with the square of the largest block. For a threshold query such as \IS($a$) \op{AND} \NEAR(\IS($b$), $d$) $\ge p_{\min}$, the score is $P(\IS(a)) \cdot \max P(\IS(b))$, and since both factors are at most one, an answer requires both factors to be at least $p_{\min}$. We therefore push the \IS\ selections below the join and keep only candidates with $P \ge p_{\min}$ on both sides, which is exact for threshold answers. The surviving candidates are joined either densely, when the product of the two candidate sets is small, or by an exact uniform-grid hash join: each witness is inserted into every grid cell of its box dilated by $d$, and each subject probes the cells of its own box.

\subsection{Semantic Cracking}
\label{sec:cracking}
\begin{figure}[t]
\centering
\setlength{\tabcolsep}{2pt}
\begin{tabular}{cc}
\includegraphics[width=0.47\columnwidth]{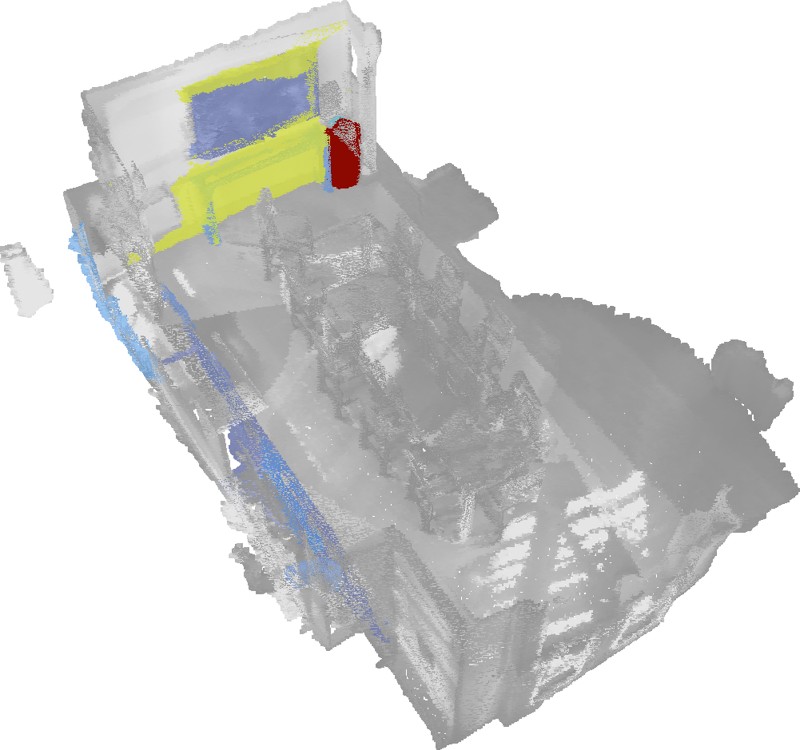} &
\includegraphics[width=0.47\columnwidth]{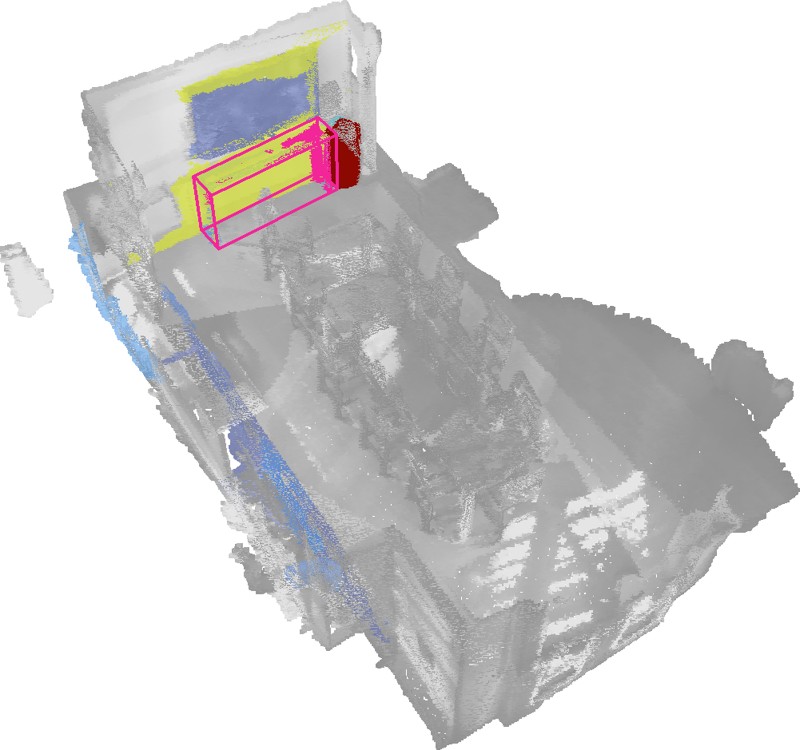} \\
\footnotesize (a) before: no object explains it & \footnotesize (b) after: a new tuple\\
\end{tabular}
\vspace{-0.6em}
\caption{\textbf{Semantic cracking} for \IS('radiator'). (a)~Before the query, no stored object reaches the trigger $\theta$; colors show the probabilities relative to the best, still unlikely, candidate. (b)~Phase~1 calls the click oracle, which segments the radiator under the window (magenta). The new tuple is stored with provenance \texttt{query:radiator}, so the next query for it runs at the speed of the stored relation.}
\label{fig:crack}
\vspace{-1em}
\end{figure}

Automatic ingest finds about 70\% of the objects at IoU~0.5. If a query asks for a missed object, the stored relation cannot answer it, and re-processing the scan for every such query would remove the benefit of materialization. Database cracking~\cite{idreos2007cracking} faces the same trade-off for indexes and resolves it by doing the work as a side effect of queries, only for the data that is actually queried. We apply this idea to semantics. When phase~1 finds that no object explains $c$, a refinement operator creates the object:
\begin{itemize}
\item \textit{Click oracle (training-free).} We compute the per-voxel relevance of $c$ with Eq.~\eqref{eq:dense}, click the densest high-relevance voxel, and keep adding clicks where relevance is high but the mask is missing, up to three clicks.
\item \textit{Text decoder (trained).} The decoder of Sec.~\ref{sec:textdecoder} segments ``the \{$c$\}'' directly.
\end{itemize}
\textbf{Fig.~\ref{fig:crack}} shows an example with the click oracle.

\vspace{0.2em}
\noindent\textbf{Admission control.} A refinement operator always returns \emph{some} mask, also for words that do not occur in the scene. If every such mask were stored, spurious tuples would accumulate and take ranks from ordinary queries. We therefore apply three rules (\textbf{Alg.~\ref{alg:plan}}). (i)~\textit{Deduplication}: a mask that overlaps a stored object with IoU above 0.5 maps $c$ to that object, which resolves most synonyms. (ii)~\textit{Verify before admit}: a new tuple is stored only if its own confidence is at least 0.3 and it satisfies $P(\IS(c)\mid o^*) \ge \theta$ under the same calibrated predicate that answers queries; otherwise $c$ goes to the negative cache. (iii)~\textit{Budget}: cracked tuples are capped at 20\% of the ingested tuples, and the least-used one is evicted first. Since cracking uses the same calibrated predicate as querying, a tuple is admitted only if its evidence agrees with the query word, not only the operator that produced it.

\section{Ingest Operators}
\label{sec:operators}

Users also interact with a scan beyond queries: they click an object and ask its name, segment an object from text, or correct a mask. This section describes these operators. All of them keep the positive-click path of the segmenter unchanged and add capacity beside it.

\subsection{Click-to-Name: 3D Proposes, VLM Chooses}
\label{sec:naming}
The 3D evidence of Sec.~\ref{sec:semantics} knows the geometry of a clicked object but recognizes it poorly, while a vision-language model (VLM) recognizes objects well but struggles with renderings of point clouds. We combine them in two steps. First, \textit{3D proposes}: we score a prior vocabulary, the training vocabulary together with the 1{,}198 LVIS~\cite{lvis} names, with Eq.~\eqref{eq:poe} and keep the top five candidates. Second, \textit{the VLM chooses}: we render the object highlighted in red from several viewpoints and ask Qwen2.5-VL~\cite{qwen25vl} to answer with a letter from A to E. Reading the log-probabilities of the letters instead of free text keeps the answer inside the candidate list. The final name maximizes $(1-w)\log \hat{p}(\ell_j \mid o) + w \log p_{\text{vlm}}(\ell_j \mid o)$ with $w=0.5$, where $\hat{p}$ is Eq.~\eqref{eq:poe} renormalized over the five candidates.

\subsection{Text-Prompted Decoder}
\label{sec:textdecoder}
Segmenting ``the \{$c$\}'' needs a mask from text alone. Adding text tokens to the click decoder could not learn text, and fine-tuning it on one dataset hurt click accuracy. We therefore keep the click decoder frozen and train a separate copy of it, with its own mask head, for text prompts. The prompt token is the CLIP text embedding of $c$, and the dense features $\dense_i$ enter only as attention keys. This decoder also serves as the trained refinement operator of semantic cracking.

\subsection{Negative Clicks for a Positive-Only Segmenter}
\label{sec:negclicks}
In interactive segmentation, a mask that spills onto a neighbor needs a \emph{negative} click. A segmenter trained with positive clicks only has no such input, so once its mask spills, more clicks do not help.

\vspace{0.2em}
\noindent\textbf{Test-time token tuning.} The segmenter predicts mask logits $\mathbf{z}=\mathbf{E}\mathbf{m}$ as a dot product between refined voxel embeddings $\mathbf{E}\in\mathbb{R}^{N\times D}$ and a mask token $\mathbf{m}\in\mathbb{R}^{D}$. We decode the positive clicks once, keep $\mathbf{E}$ fixed, and optimize only $\mathbf{m}$ and a scalar bias $b$ so that all clicks $k\in K$ with labels $y_k\in\{+1,-1\}$ are respected:
\begin{equation}
\min_{\mathbf{m}, b}\; \frac{1}{|K|}\sum_{k\in K} \text{softplus}\big(2-y_k\,(\mathbf{E}_k^{\top}\mathbf{m} + b)\big) + \lambda\frac{\|\mathbf{m}-\mathbf{m}_0\|^2}{\|\mathbf{m}_0\|^2},
\label{eq:ttt}
\end{equation}
where $\mathbf{E}_k$ is the embedding of the clicked voxel, the constant~2 is a margin, $\mathbf{m}_0$ is the token predicted from the positive clicks, and $\lambda=10$. The second term keeps the mask close to the original where clicks give no evidence. We run 30 Adam steps on cached embeddings, which takes 43~ms per click.

\vspace{0.2em}
\noindent\textbf{Corrective decoder.} We also train a copy of the decoder that knows click types: learned positive and negative embeddings are added to the prompt tokens, and the previous mask enters as a dense prompt. If all clicks are positive, the original decoder is used unchanged. We train it with simulated corrective clicks on ScanNet, nuScenes, and SemanticKITTI, and token tuning can run on top of it.

\subsection{From a Phone Video to a Queryable Scene}
\label{sec:video}
We keep the sharpest frame out of every three, reconstruct depth and camera poses with VGGT~\cite{vggt}, and recover metric scale from Depth-Anything-V2~\cite{depthanythingv2} as the median depth ratio on eight frames. Gravity is aligned by rotating the largest roughly horizontal plane to $+z$. Since the reconstruction comes with real photos, a clicked object is named from a photo instead of a rendering: we project its points into every frame with an occlusion test, choose the two frames where most of the object is visible near the image center, and ask the VLM to name the object inside a red box on the original frame. The cameras also provide the image evidence $\img_o$ of Sec.~\ref{sec:ingest}. Dense 3D features trained on clean scans can fail on such reconstructions. Our ingest therefore checks the share of the most frequent non-structural dense label among object voxels and drops the dense expert if it exceeds 0.75 (a \emph{collapse guard}); Sec.~\ref{sec:exp_wild} reports where this rule fails.

\section{Experiments}
\label{sec:experiments}

We evaluate \name\ along five questions. How good are the stored objects compared with recent open-vocabulary 3D systems, under their own protocols (Sec.~\ref{sec:exp_compare})? Do \ovql\ semantics give better and calibrated answers (Sec.~\ref{sec:exp_semantics})? What do ingest, queries, joins, and cracking cost, from one room to a campus (Sec.~\ref{sec:exp_systems})? How good are the ingest operators (Sec.~\ref{sec:exp_operators})? Does the system work on a phone capture (Sec.~\ref{sec:exp_wild})?

\subsection{Experimental Setup}
\label{sec:setup}

\noindent\textbf{Datasets.} Indoor: Replica~\cite{straub2019replicadatasetdigitalreplica} (the 8 NICE-SLAM scenes), ScanNet and ScanNet200~\cite{scannet,rozenberszki2022scannet200}, S3DIS~\cite{s3dis} (Area~5), and Matterport3D~\cite{Matterport3D}. Buildings: the 16 multi-floor HouseLayout3D buildings~\cite{bieri2025houselayout3d}. Outdoor LiDAR: nuScenes~\cite{nuscenes} and SemanticKITTI~\cite{semantickitti}. Attributes: OpenScan~\cite{zhao2024openscan}. Out of domain: the UnderOneFacade~\cite{underonefacade} test split, 17 terrestrial and mobile laser scans of fa\c{c}ades in the UK, Germany, and Singapore with 15 architectural classes. Replica, S3DIS, UnderOneFacade, and the unseen Matterport3D classes are held out from every trained component.


\vspace{0.3em}
\noindent\textbf{Protocol.} Nothing is tuned on a test set. The dense model, the proposal mode, the labelling setting, and the image column (encoder, crops, and weight $\omega=0.75$) are chosen on development scenes (S3DIS Area~1 and 30 ScanNet \emph{train} scenes with their frames). For the comparison in Sec.~\ref{sec:exp_compare}, this setting doubles the temperature, sets $\beta=0$, and ranks by $\sqrt{P}\,s_o$. For the comparison with OVI-MAP, our evaluator reproduces OVI-MAP's official evaluation code to five decimals on the same predictions. Published numbers of other systems are copied from their papers; where we re-run a system, we say so.

\subsection{Comparison with Open-Vocabulary 3D Systems}
\label{sec:exp_compare}

\begin{table*}[t]
\caption{Comparison under the protocol of OVI-MAP~\cite{deng2026ovimap}: same scenes, classes, per-vertex scoring, and instance evaluator. Rows above the first line are copied from OVI-MAP. ``Our run'': official OVO-SLAM code (GT poses, every frame) scored with our evaluator. All \name\ settings, including the image encoder and weight, are chosen on development scenes (S3DIS Area~1 and 30 ScanNet \emph{train} scenes); the lifted-2D row uses leave-one-scene-out cross-validation.}
\label{tab:compare}
\centering
\footnotesize
\setlength{\tabcolsep}{4.0pt}
\begin{tabular}{@{}llcccccccccc@{}}
\toprule
 & & \multicolumn{5}{c}{Replica (8 scenes, 51 classes)} & \multicolumn{5}{c}{ScanNet (18 scenes, ScanNet200 labels)}\\
\cmidrule(lr){3-7}\cmidrule(lr){8-12}
method & input & mIoU & mAcc & AP25 & AP50 & AP & mIoU & mAcc & AP25 & AP50 & AP\\
\midrule
Mask3D~\cite{Schult23ICRA} + OpenMask3D~\cite{openmask3d} & mesh + RGB-D & 18.7 & 29.4 & 6.8 & 4.5 & 3.2 & 8.6 & 17.5 & 10.4 & 8.0 & 5.1\\
Segment3D~\cite{Segment3D} + OpenMask3D~\cite{openmask3d} & mesh + RGB-D & 17.3 & 30.9 & 19.9 & 15.2 & 9.0 & 4.5 & 13.5 & 5.0 & 3.9 & 2.3\\
OpenScene~\cite{Peng2023OpenScene} & mesh + RGB & 19.8 & 33.9 & -- & -- & -- & 10.3 & 17.3 & -- & -- & --\\
OVO-SLAM~\cite{martins2024ovoslam} & RGB-D stream & 24.9 & 34.0 & 28.1 & 17.5 & 9.1 & 14.6 & 27.8 & 19.4 & 12.6 & 5.5\\
OVI-MAP~\cite{deng2026ovimap} & RGB-D stream & 26.5 & 32.2 & 34.5 & 21.2 & 8.5 & 17.5 & 27.6 & 23.4 & 15.7 & 7.2\\
\midrule
OVO-SLAM, SigLIP, our run & RGB-D stream & 27.4 & 39.9 & 28.0 & 19.5 & 11.3 & -- & -- & -- & -- & --\\
OVO-SLAM, TextRegion + PE-Core, our run & RGB-D stream & \best{33.4} & \best{55.0} & \best{38.7} & 23.8 & 12.4 & -- & -- & -- & -- & --\\
\midrule
\name, geometry only & mesh & 17.5 & 27.0 & 18.0 & 16.0 & 13.8 & 15.1 & 21.2 & 18.4 & 14.0 & 9.5\\
\name\ + image, SigLIP-L (OVI-MAP's encoder) & mesh + RGB-D & 29.8 & 40.3 & 33.1 & 27.3 & 21.2 & \best{29.9} & \best{43.1} & \best{39.4} & \best{31.3} & \best{20.9}\\
\name\ + image, SigLIP-so400m (chosen on dev) & mesh + RGB-D & \underline{31.6} & \underline{44.1} & 34.8 & \best{30.6} & \best{24.7} & \underline{28.8} & \underline{42.8} & 38.1 & \underline{30.1} & \underline{20.0}\\
\name\ + image, SigLIP-L + lifted 2D proposals & mesh + RGB-D & 29.0 & 41.5 & \underline{35.0} & \underline{28.1} & \underline{21.9} & -- & -- & -- & -- & --\\
\bottomrule
\end{tabular}
\vspace{-1em}
\end{table*}

\textbf{Tab.~\ref{tab:compare}} compares \name\ with offline and online open-vocabulary 3D systems under the exact protocol of OVI-MAP~\cite{deng2026ovimap}: every stored object is labelled with its most probable class and scored on the ground-truth mesh vertices. With OVI-MAP's own SigLIP-L encoder, \name\ is better than OVI-MAP on all five metrics on ScanNet (29.9 mIoU and 20.9 strict AP vs.\ 17.5 and 7.2) and on four of five on Replica; with the encoder chosen on development scenes, on all five on Replica (24.7 vs.\ 8.5 strict AP). From geometry alone, strict AP is already higher (13.8 vs.\ 8.5 on Replica, 9.5 vs.\ 7.2 on ScanNet), but mIoU is lower, because large surfaces that no proposal covers fall back to per-point evidence. Lifted 2D proposals raise AP25 on Replica from 33.1 to 35.0. Three of the 18 ScanNet scenes are training scenes of our segmenter and of the OpenScene and Mask3D models, but on the 15 val scenes alone every \name\ row is equal or better (\eg 30.6 vs.\ 29.9 mIoU).

\vspace{0.3em}
\noindent\textbf{A stronger online baseline.} We also re-ran the official OVO-SLAM code on Replica. Its default configuration reproduces its paper (27.4 vs.\ 27.0 mIoU). Its newest variant, with TextRegion features and a PE-Core encoder, leads \name\ by 1.8 mIoU, 10.9 mAcc, and 3.9 AP25, while \name\ leads on strict instance quality (30.6 vs.\ 23.8 AP50, twice the AP). OVO-SLAM is online, \name\ offline with the full scan; they take 13.8 to 24.6~min and 37~s per scene on one A100 slice.

\begin{table}[t]
\caption{Where the gains come from: proposals vs.\ image evidence vs.\ decoding (OVI-MAP protocol; mIoU / AP). ``GT masks'': one oracle mask per ground-truth instance. SigLIP-so400m.}
\label{tab:ablation}
\centering
\footnotesize
\setlength{\tabcolsep}{3.2pt}
\resizebox{\columnwidth}{!}{%
\begin{tabular}{@{}lcccc@{}}
\toprule
 & \multicolumn{2}{c}{Replica (8)} & \multicolumn{2}{c}{ScanNet (15 val)}\\
\cmidrule(lr){2-3}\cmidrule(lr){4-5}
evidence and decoding & ours & GT masks & ours & GT masks\\
\midrule
geometry only & 17.5 / 13.8 & 17.8 / 18.0 & 16.3 / 11.5 & 15.8 / 17.2\\
image only (argmax) & 26.6 / 19.0 & 37.5 / \best{46.6} & 25.2 / 19.5 & 32.2 / \best{40.4}\\
3D + image (PoE) & \best{31.6} / \best{24.7} & \best{41.4} / 43.8 & \best{29.4} / \best{20.5} & \best{38.4} / 40.2\\
\bottomrule
\end{tabular}}
\vspace{-1em}
\end{table}

\vspace{0.3em}
\noindent\textbf{Where the gains come from.} \textbf{Tab.~\ref{tab:ablation}} replaces our proposals by ground-truth masks. Image evidence is the largest factor for semantics (+13 to 14 mIoU over geometry alone), and proposals are the largest factor for instance AP: oracle masks lift image-only AP from 19.0 to 46.6 on Replica. The product of experts adds 4 to 5 mIoU over image evidence alone, but AP only with imperfect masks, which it re-ranks. Image-only decoding on our proposals already beats OVI-MAP's strict AP (19.0 vs.\ 8.5): tight masks explain that margin.

\begin{table}[t]
\caption{Open-vocabulary instance segmentation on ScanNet200 val (312 scenes, AP). Published rows use multi-view RGB crops with Mask3D masks trained on ScanNet200; they are copied from Search3D~\cite{takmaz2025search3d} and Details Matter~\cite{detailsmatter} (top-1 protocol). Our image column uses OpenScene's processed frames (every 20th frame, $320{\times}240$), with all settings chosen on ScanNet train development scenes.}
\label{tab:scannet200}
\centering
\footnotesize
\setlength{\tabcolsep}{5pt}
\begin{tabular}{@{}lcccc@{}}
\toprule
method & AP & head & common & tail\\
\midrule
OpenMask3D~\cite{openmask3d} & 15.4 & 17.1 & 14.1 & 14.9\\
Open3DIS, 2D + 3D~\cite{nguyen2024open3dis} & 23.7 & \best{27.8} & \best{21.2} & \best{21.8}\\
Search3D, SigLIP~\cite{takmaz2025search3d} & 23.0 & 26.3 & \best{21.2} & 21.4\\
Details Matter, 2D + 3D~\cite{detailsmatter} & \best{25.8} & -- & -- & --\\
\midrule
\name, geometry only & 6.1 & 14.0 & 1.7 & 2.1\\
\name\ + image evidence & 15.3 & 21.3 & 12.1 & 12.1\\
\bottomrule
\end{tabular}
\vspace{-1em}
\end{table}

\vspace{0.3em}
\noindent\textbf{Long tail.} \textbf{Tab.~\ref{tab:scannet200}} shows the weakest setting for \name: the 198 classes of ScanNet200. From geometry alone, common and tail classes reach only about 2 AP. Image evidence raises AP to 15.3 and common and tail classes to 12.1, still below Search3D, Open3DIS, and Details Matter (23.0 to 25.8), which all use a mask network trained on ScanNet200.

\subsection{Query Semantics}
\label{sec:exp_semantics}

\begin{table}[t]
\caption{Relational queries \IS($a$) \op{AND} \NEAR(\IS($b$), 0.5), AP / AP50, on the same stored objects and queries. \emph{Label then filter} uses the argmax over the dataset's classes; \emph{vector search + predicates} composes cosine scores with \ovql's \NEAR\ and max witness, without calibration. \ovql\ uses $|B|=234$ (ECE 0.012--0.016).}
\label{tab:relational}
\centering
\footnotesize
\setlength{\tabcolsep}{3.5pt}
\begin{tabular}{@{}lccc@{}}
\toprule
 & S3DIS & \multicolumn{2}{c}{Replica}\\
\cmidrule(lr){2-2}\cmidrule(lr){3-4}
query evaluation & 3D only & 3D only & + image\\
\midrule
phrase embedding & 10.7 / 17.7 & 17.4 / 21.0 & 14.8 / 23.7\\
label then filter & 7.2 / 9.4 & 2.6 / 3.2 & 7.8 / 10.9\\
vector search + predicates & \best{15.5} / \best{26.7} & 20.2 / 26.1 & \best{26.0} / \best{36.9}\\
\ovql\ (calibrated) & 13.8 / 22.6 & \best{21.9} / \best{30.7} & 25.5 / 36.5\\
\bottomrule
\end{tabular}
\vspace{-1em}
\end{table}

\begin{figure*}[t]
\centering
\includegraphics[width=0.92\textwidth]{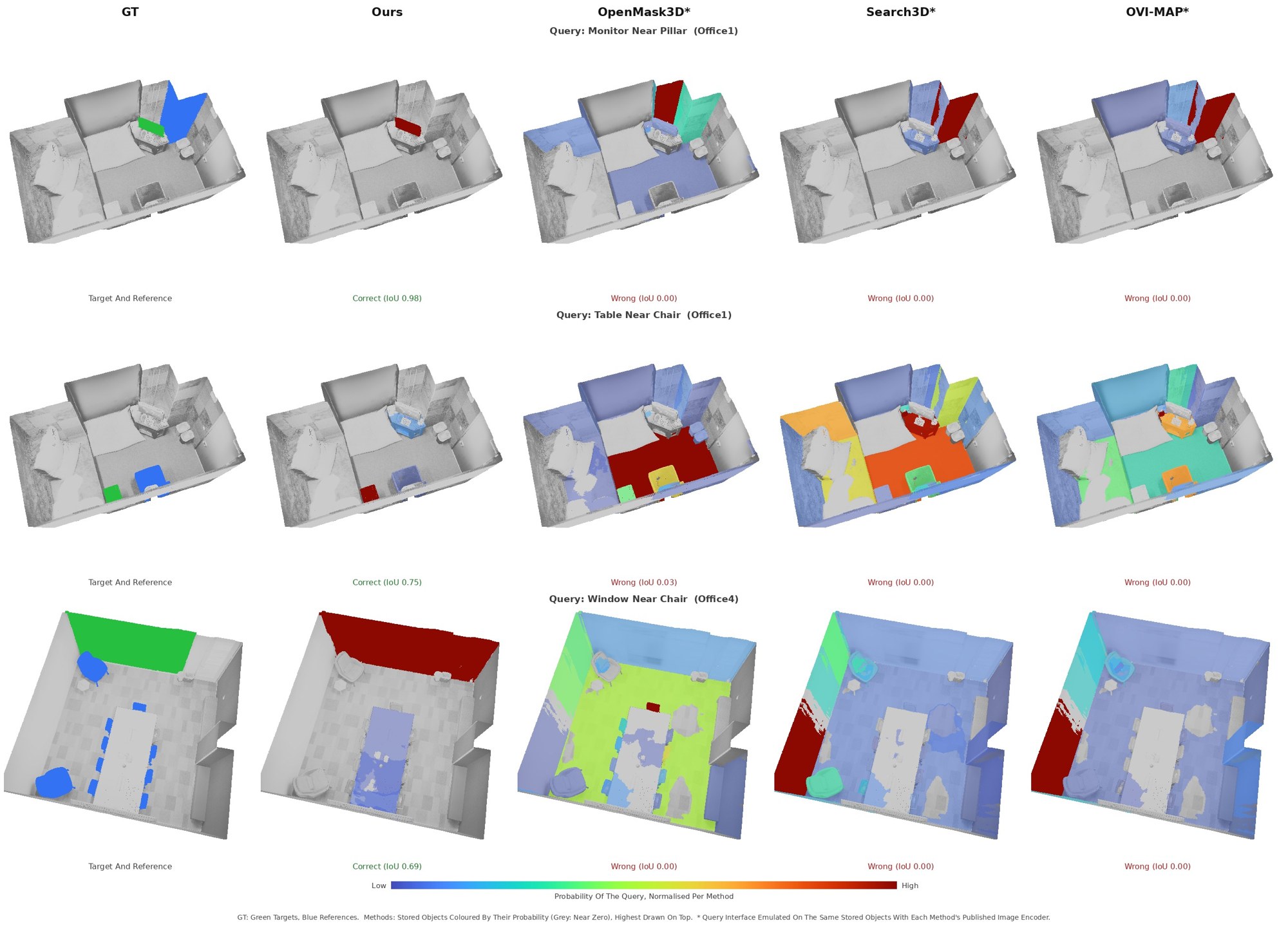}
\vspace{-0.6em}
\caption{\textbf{Relational queries on Replica.} Green: ground-truth targets; blue: ground-truth references. \name\ evaluates \IS($a$) \op{AND} \NEAR(\IS($b$), 0.5) over the stored relation. The other columns answer by embedding the phrase ``$a$ near a $b$'' and returning the most similar object. Their query interfaces are emulated ($^*$) on the same stored objects with each method's published image encoder (CLIP ViT-L/14 crops for OpenMask3D, SigLIP so400m crops for Search3D, view-selected SigLIP-L crops for OVI-MAP), so the figure isolates the query semantics, not the mask quality. Phrase embedding returns the most salient noun of the phrase, often the reference (the pillar) or a large surface (the floor), instead of the target. Over all 40 relational queries on Replica, \name\ is correct where all three are wrong on 5 queries, and one of them is correct where \name\ is wrong on 3.}
\label{fig:relational}
\vspace{-1em}
\end{figure*}

\noindent\textbf{Relational queries.} \textbf{Tab.~\ref{tab:relational}} compares \ovql\ with three ways in which existing systems could answer a relational question. Embedding the whole phrase is clearly worse (AP50 17.7 vs.\ 22.6 on S3DIS, 21.0 vs.\ 30.7 on Replica), because the embedding is dominated by the most salient noun and often returns the reference or a large surface (\textbf{Fig.~\ref{fig:relational}}). Labelling every object first and filtering afterwards fails: an argmax on a near-synonym (``closet door'' for \textit{door}) loses the object, and one mislabel removes the witness of \NEAR. Vector search with \ovql's own \NEAR\ and max witness recovers almost all of the gain ($\pm$1.7 AP), so the ranking gain comes from \emph{evaluating the structure of the query}, not from calibration. What \ovql\ adds is a \emph{probability} (ECE 0.012 to 0.016): a threshold, an expected count, or a ranking across scenes means the same in every room, which a cosine score does not. The witness aggregation (maximum, noisy-OR, clipped count) changes AP50 by at most 0.6.

\begin{figure}[t]
\centering
\begin{tikzpicture}
\begin{axis}[
  ybar, width=\columnwidth, height=4.0cm,
  bar width=4.2pt,
  ymode=log, log origin=infty, ymin=0.002, ymax=0.5,
  ylabel={ECE (log scale)}, ylabel style={font=\footnotesize},
  symbolic x coords={sntrain,snval,replica,s3dis,nusc},
  xtick=data,
  xticklabels={ScanNet train, ScanNet val, Replica, S3DIS, nuScenes},
  xticklabel style={font=\scriptsize}, yticklabel style={font=\scriptsize},
  enlarge x limits=0.13,
  legend style={font=\scriptsize, draw=none, legend columns=4, at={(0.5,1.03)}, anchor=south, /tikz/every even column/.append style={column sep=4pt}},
  ymajorgrids, grid style={gray!20},
  axis x line*=bottom, axis y line*=left,
]
\addplot[fill=cbase!60, draw=none] coordinates {(sntrain,0.213) (snval,0.198) (replica,0.175) (s3dis,0.213) (nusc,0.287)};
\addplot[fill=corange!70, draw=none] coordinates {(sntrain,0.118) (snval,0.111) (replica,0.041) (s3dis,0.056) (nusc,0.086)};
\addplot[fill=cours!80, draw=none] coordinates {(sntrain,0.015) (snval,0.015) (replica,0.015) (s3dis,0.022) (nusc,0.017)};
\addplot[fill=cdec!80, draw=none] coordinates {(sntrain,0.004) (snval,0.004) (replica,0.010) (s3dis,0.009) (nusc,0.010)};
\legend{$|B|{=}1$, $|B|{=}4$, $|B|{=}234$ (ours), + Platt}
\end{axis}
\end{tikzpicture}
\vspace{-0.8em}
\caption{\textbf{Calibration of \IS($c$).} Expected calibration error with different background vocabularies $B$. The background competition is what calibrates the predicate: a single background word gives ECE around 0.2, while the 234-word training vocabulary gives 0.015 to 0.022 on all five datasets, including outdoor LiDAR. Two Platt-scaling parameters fitted on ScanNet train reduce it further on every dataset. ECE is measured over objects and the classes present in their scene; queries for absent classes are discussed in Sec.~\ref{sec:limitations}.}
\label{fig:calibration}
\vspace{-1em}
\end{figure}
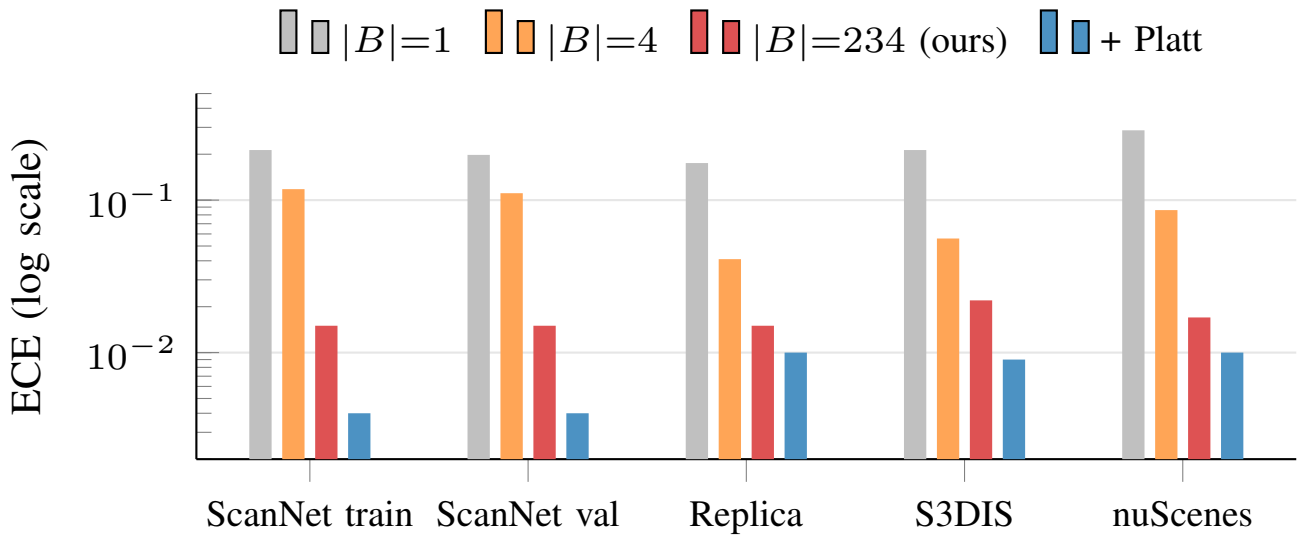

\begin{figure}[t]
\centering
\includegraphics[width=\columnwidth]{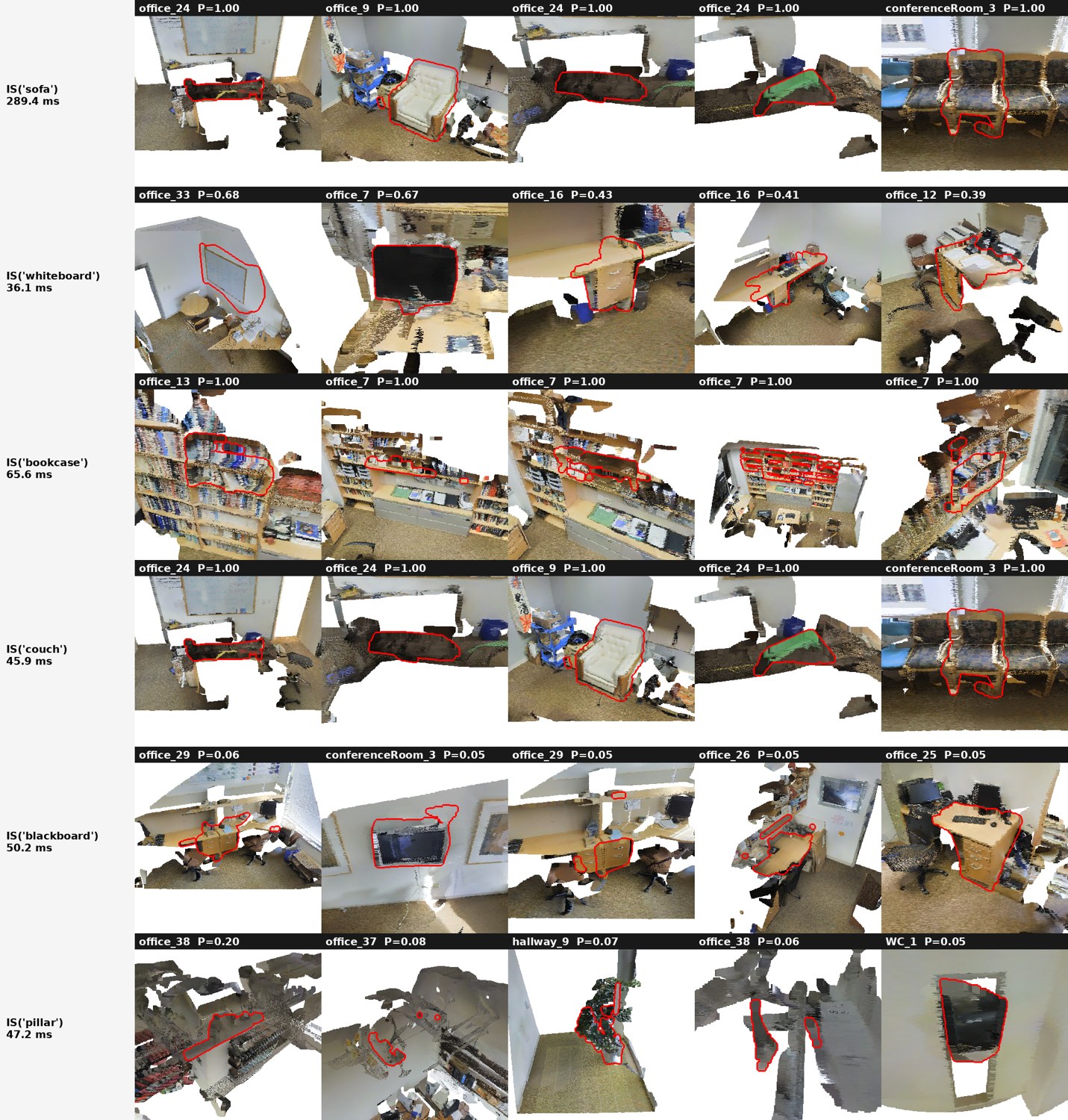}
\vspace{-1.6em}
\caption{\textbf{Building-scale queries on S3DIS Area~5} (68 rooms, one relation). Each row shows the top-5 objects for one \IS\ query with their room and probability. Synonyms (\textit{sofa}, \textit{couch}) return the same objects. For concepts that do not exist in the building (\textit{blackboard}, \textit{pillar}), all probabilities stay low ($\le 0.20$), so a \op{THRESHOLD} returns an empty answer instead of wrong objects. Latencies include the first-time refinement attempt of semantic cracking.}
\label{fig:building}
\vspace{-1em}
\end{figure}

\vspace{0.3em}
\noindent\textbf{Calibration.} We measure the expected calibration error (ECE) of \IS($c$) over every pair of an object and a class present in the scene, where the label is positive if the object overlaps a ground-truth instance of the class with IoU at least 0.5. \textbf{Fig.~\ref{fig:calibration}} shows that the background vocabulary decides calibration. With the 234-word training vocabulary, ECE is 0.015 to 0.022 on all five datasets, 2.5 to 8 times lower than with four background words, while IS-query AP changes by at most 1.3. Platt scaling fitted on ScanNet train only transfers to all other datasets, including outdoor LiDAR, with ECE 0.004 to 0.010. At building scale, absent concepts keep low probabilities (\textbf{Fig.~\ref{fig:building}}). This ECE is over classes present in the scene, where most pairs are easy negatives; it does not make $P>0.5$ a good rule for answer sets, because true objects often split their mass over near-synonyms (Sec.~\ref{sec:limitations}).

\begin{table}[t]
\caption{Query accuracy on a workload of \IS\ queries for the classes present in each scene (instance AP over IoU 0.50:0.95). The baseline answers with the segmenter's closed text head on the same stored objects. Computed with the engine's four-word background; with $|B|=234$, \IS-query AP changes by at most 1.3 (Sec.~\ref{sec:exp_semantics}).}
\label{tab:queries}
\centering
\footnotesize
\setlength{\tabcolsep}{4pt}
\begin{tabular}{@{}lcccc@{}}
\toprule
engine & S3DIS & Replica & nuScenes & SemKITTI\\
\midrule
SNAP~\cite{snap} text head & 10.5 & 14.8 & 7.9 & 13.9\\
\name & 15.4 & \best{19.9} & 12.7 & 18.0\\
\name\ + cracking & \best{15.5} & 18.9 & \best{13.9} & \best{20.6}\\
\bottomrule
\end{tabular}
\vspace{-1em}
\end{table}

\vspace{0.3em}
\noindent\textbf{Query accuracy.} \textbf{Tab.~\ref{tab:queries}} evaluates a workload of \IS\ queries against the segmenter's own closed text head on the same stored objects. \name\ improves AP by 4.1 to 5.1 points on all four datasets. On nuScenes and SemanticKITTI, the text head was trained on exactly these classes, so these are improvements over an in-domain baseline. Cracking improves the outdoor datasets by 1.2 and 2.6 AP, where proposals miss more small objects, and is neutral indoors, where the stored relation already covers the queried classes. Queries by synonym instead of class name lower AP by 0.6 to 5.0 points, while ECE stays unchanged: calibration survives paraphrase, but ranking partly does not.

\subsection{Query Processing}
\label{sec:exp_systems}

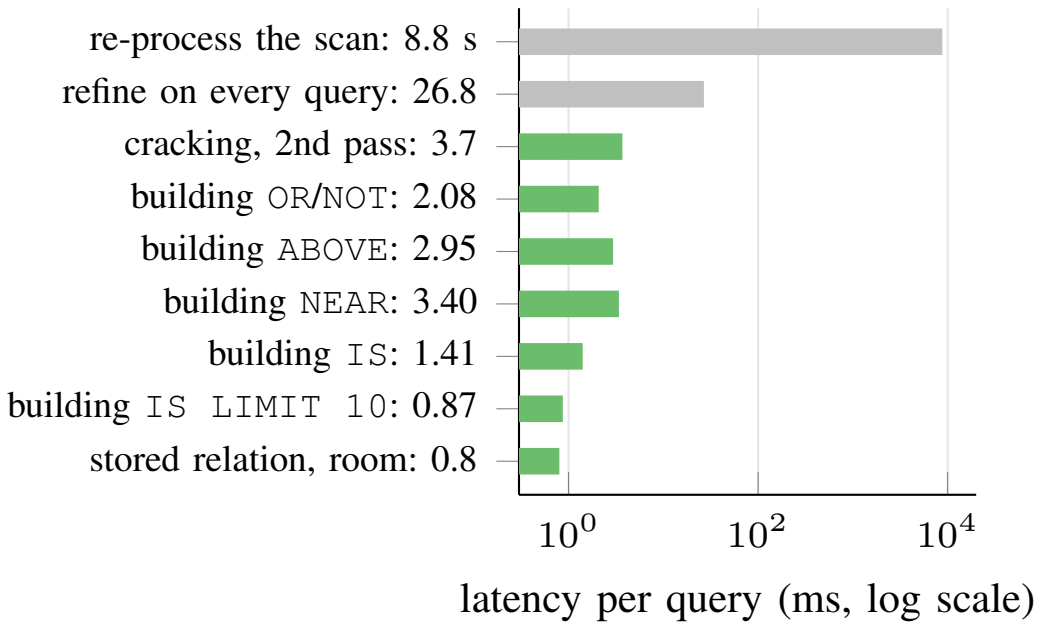
\begin{figure}[t]
\centering
\begin{tikzpicture}
\begin{axis}[
  xbar, xmode=log, log basis x=10, log origin=infty,
  width=0.52\columnwidth, height=4.8cm,
  bar width=5pt, bar shift=0pt,
  xmin=0.3, xmax=20000,
  xlabel={latency per query (ms, log scale)},
  xlabel style={font=\footnotesize},
  symbolic y coords={reproc,refine,crack,or,above,near,is,islim,room},
  ytick={reproc,refine,crack,or,above,near,is,islim,room},
  yticklabels={re-process the scan: 8.8 s, refine on every query: 26.8, cracking{,} 2nd pass: 3.7, building \texttt{OR}/\texttt{NOT}: 2.08, building \texttt{ABOVE}: 2.95, building \texttt{NEAR}: 3.40, building \texttt{IS}: 1.41, building \texttt{IS LIMIT 10}: 0.87, stored relation{,} room: 0.8},
  y dir=reverse,
  yticklabel style={font=\scriptsize},
  xticklabel style={font=\scriptsize},
  enlarge y limits=0.08,
  xmajorgrids, grid style={gray!20},
  axis x line*=bottom, axis y line*=left,
]
\addplot[fill=cbase!60, draw=none] coordinates {(8788,reproc) (26.8,refine)};
\addplot[fill=cdb!70, draw=none] coordinates {(3.7,crack) (2.08,or) (2.95,above) (3.40,near) (1.41,is) (0.87,islim) (0.8,room)};
\end{axis}
\end{tikzpicture}
\vspace{-0.8em}
\caption{\textbf{Query latency} (ms unless noted). Querying the stored relation of an S3DIS room takes 0.8~ms, 10{,}936$\times$ faster than re-processing the scan. Queries over the 68-room building take 0.9 to 3.4~ms, and cracking with the trained text decoder brings repeated queries back close to the stored-relation speed.}
\label{fig:latency}
\vspace{-1em}
\end{figure}

\noindent\textbf{Materialization.} Ingest costs 2.3~s to encode and 6.6~s to materialize an S3DIS room, plus 10 to 17~s per Replica scene for the image evidence, and it is paid once. A query on the stored relation then takes 0.8~ms, while re-processing the scan for each query takes 8.8~s (\textbf{Fig.~\ref{fig:latency}}). The relation is 1.98~MB per room, 6.7$\times$ smaller than the raw coordinates. S3DIS Area~5 is stored as one relation of 68 rooms and 5{,}149 objects in 171~MB instead of 945~MB, and queries over it take 0.9 to 3.4~ms.

\begin{table}[t]
\caption{Spatial joins over 16 HouseLayout3D buildings (354 rooms, 19{,}044 objects, 33 levels). Recall is the share of the answers of the unpartitioned join that a partitioning returns; ``cells'' is the join work in millions of pairs per query.}
\label{tab:partition}
\centering
\footnotesize
\setlength{\tabcolsep}{3.2pt}
\begin{tabular}{@{}lcccccr@{}}
\toprule
 & \multicolumn{4}{c}{\NEAR($d$) recall (\%)} & & \\
\cmidrule(lr){2-5}
partitioning & 0.25 & 0.5 & 1.0 & 2.0 & ms & cells\\
\midrule
global & 100 & 100 & 100 & 100 & 2.45 & 1.72\\
room & 84.9 & 81.1 & 75.6 & 68.0 & 3.11 & 0.25\\
room + door & 89.9 & 86.6 & 82.2 & 76.9 & 2.62 & 0.80\\
level & 99.2 & 98.0 & 95.2 & 92.8 & 1.70 & 1.59\\
room + halo $h{=}1$ & 100 & 100 & 100 & 95.1 & 2.14 & 1.06\\
room + halo $h{=}2$ & 100 & 100 & 100 & 100 & 2.09 & 1.54\\
\bottomrule
\end{tabular}
\vspace{-1em}
\end{table}

\vspace{0.3em}
\noindent\textbf{Spatial joins in buildings.} \textbf{Tab.~\ref{tab:partition}} tests the partitioned join on the 16 HouseLayout3D buildings. Our training-free level detection finds 33 levels, exactly the number annotated in HouseLayout3D. Partitioning by room loses 15 to 32\% of the \NEAR\ answers, because many region boundaries in these buildings are openings, not walls, and adding door connections recovers only part of the loss. A halo of $h \ge d$ returns all answers, as Proposition~1 states, with 38\% less join work than the global join. Vertical predicates show the opposite problem: about half of the global \ABOVE\ and \op{BELOW} answers (18{,}323 of 37{,}053 and 19{,}146 of 37{,}108) have their only witness on another floor, such as a lamp one floor above a table. This is why \name\ evaluates them per level.

\begin{figure}[t]
\centering
\begin{tikzpicture}
\begin{groupplot}[
  group style={group size=2 by 1, horizontal sep=1.1cm},
  width=0.56\columnwidth, height=3.9cm,
  ticklabel style={font=\scriptsize},
  label style={font=\scriptsize},
  title style={font=\footnotesize\bfseries, yshift=-4pt},
  ymajorgrids, grid style={gray!20},
  every axis plot/.append style={thick, mark size=1.5pt},
]
\nextgroupplot[title={(a) cracking workload}, xlabel={queries per room}, ylabel={probe AP50}, xmin=-15, xmax=415, ymin=0, ymax=25, xtick={0,100,200,400},
  legend style={font=\tiny, draw=none, fill=white, fill opacity=0.8, text opacity=1, at={(0.02,0.02)}, anchor=south west}]
\addplot[cbase, mark=o] coordinates {(0,21.7)(50,21.7)(100,21.7)(200,21.7)(400,21.7)};
\addplot[corange, mark=triangle*] coordinates {(0,21.7)(50,17.2)(100,12.9)(200,10.4)(400,8.6)};
\addplot[cours, mark=*] coordinates {(0,22.6)(50,22.6)(100,22.6)(200,22.6)(400,22.6)};
\legend{no cracking, cracking w/o admission, cracking + admission}
\nextgroupplot[title={(b) campus scale}, xlabel={objects}, ylabel={\NEAR\ latency (ms)}, xmode=log, ymode=log, xmin=1e4, xmax=2e6, ymin=0.2, ymax=200,
  legend style={font=\tiny, draw=none, at={(0.02,0.98)}, anchor=north west}]
\addplot[cbase, mark=square*] coordinates {(19044,2.33)(76176,9.50)(304704,25.23)(1218816,92.61)};
\addplot[cours, mark=*] coordinates {(19044,0.42)(76176,3.84)(304704,7.24)(1218816,2.55)};
\legend{padded room join, pushdown join}
\end{groupplot}
\end{tikzpicture}
\vspace{-0.6em}
\caption{\textbf{Query processing under load.} (a) 400 random \IS\ queries per S3DIS room, half of them nouns absent from the room. Without admission control, spurious cracked tuples take ranks from ordinary queries and probe AP50 falls by 60\%. With admission control, nothing spurious is stored and AP50 stays flat. (b) HouseLayout3D buildings replicated into a campus. The pushdown join keeps \NEAR\ at a few milliseconds up to 1.2 million objects, 36$\times$ faster than the padded room join.}
\label{fig:cracking_scale}
\vspace{-1em}
\end{figure}
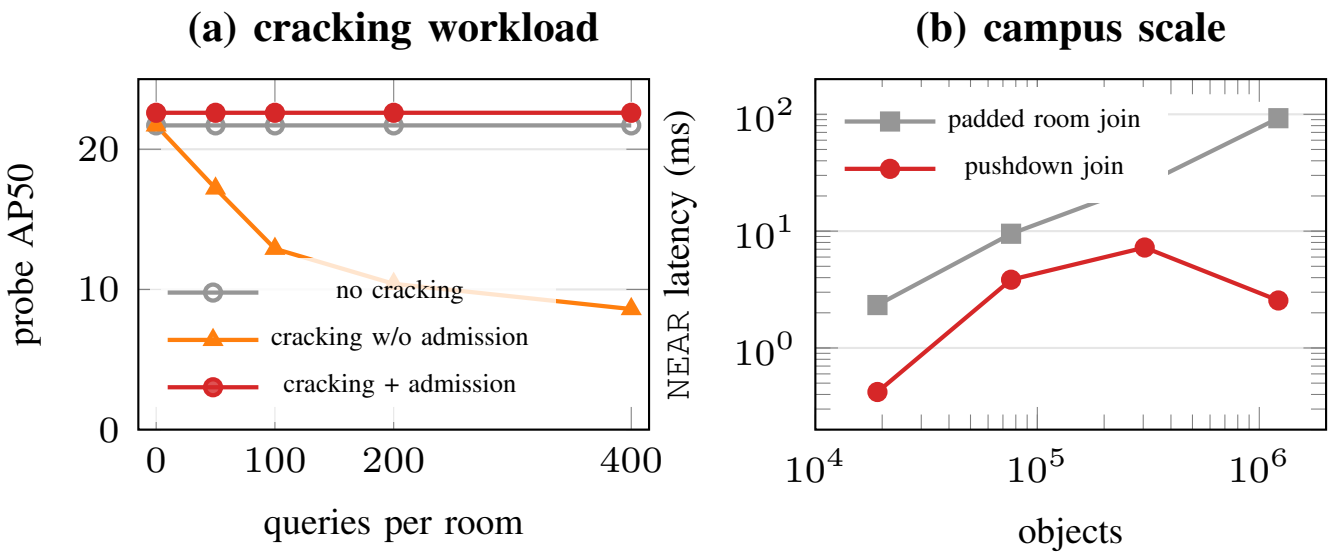

\vspace{0.3em}
\noindent\textbf{Campus scale.} We replicate the 16 building catalogs up to 1.22 million objects (\textbf{Fig.~\ref{fig:cracking_scale}}(b)). The padded room join grows to 92.6~ms and needs memory that grows with the square of the largest block. The pushdown join keeps \NEAR\ at 0.4 to 7.2~ms at every scale and takes 2.6~ms at 1.2 million objects, because the \IS\ selections leave only 120k candidates. At this scale, the relation needs selection pushdown and a spatial hash over boxes, as in classical spatial databases.

\vspace{0.3em}
\noindent\textbf{Semantic cracking.} On a two-pass workload of class names, synonyms, and absent terms on S3DIS, refining on every query costs 26.8~ms per query, while cracking with the trained text decoder brings the second pass back to 3.7~ms at almost the same AP50 (38.7 vs.\ 38.9). Long workloads, however, reveal a problem (\textbf{Fig.~\ref{fig:cracking_scale}}(a)). With 400 random queries per room, half of them for absent nouns, cracking without admission control stores 85 spurious tuples per room, and probe AP50 falls from 21.7 to 8.6. With verify-before-admit, about 63 phrases per room are resolved to an existing tuple and 175 are rejected, so nothing spurious is stored, the relation does not grow, and AP50 stays flat. Ranking by $P\cdot s_o$ adds 0.9 AP50. A new phrase costs about 35~ms on first sight, and a repeated one about 1~ms.

\subsection{Ingest Operators}
\label{sec:exp_operators}

\begin{table}[t]
\caption{Open-vocabulary semantic segmentation (mIoU) with geometry only. MP-160: Matterport3D with 160 classes, of which 63 are unseen by the segmenter. SemanticKITTI has no dense model, so the nuScenes dense model is applied cross-dataset.}
\label{tab:semantics}
\centering
\footnotesize
\setlength{\tabcolsep}{3.2pt}
\resizebox{\columnwidth}{!}{%
\begin{tabular}{@{}lccccc@{}}
\toprule
\multirow{2}{*}{method} & \multirow{2}{*}{ScanNet} & \multicolumn{2}{c}{MP-160} & \multirow{2}{*}{nuScenes} & \multirow{2}{*}{SemKITTI}\\
\cmidrule(lr){3-4}
 & & all & unseen & & \\
\midrule
OpenScene~\cite{Peng2023OpenScene}, per point & 52.0 & 9.5 & 5.5 & 26.9 & 20.8 \\
SNAP~\cite{snap} text head & 41.5 & 6.9 & 1.9 & 23.8 & \best{32.8} \\
\midrule
object pooling (Eq.~\ref{eq:pool}) & 57.2 & 10.0 & 5.5 & 27.2 & 21.5 \\
\name\ w/o relay & 56.2 & 11.5 & 5.4 & 31.4 & 31.5 \\
\name & \best{58.2} & \best{11.6} & \best{5.7} & \best{32.0} & 31.5 \\
\bottomrule
\end{tabular}}
\vspace{-1em}
\end{table}

\begin{figure}[t]
\centering
\includegraphics[width=\columnwidth]{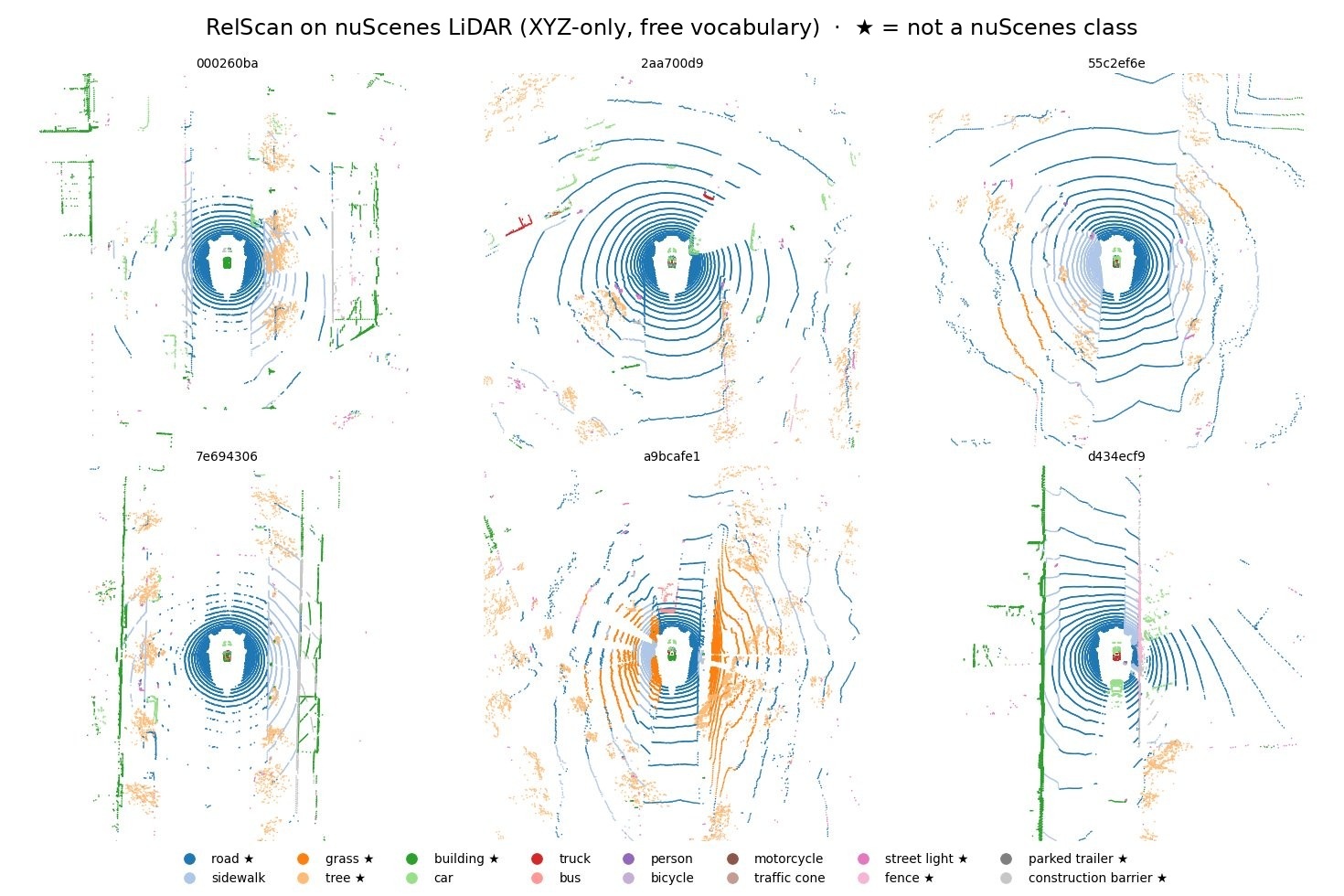}
\vspace{-1.4em}
\caption{\textbf{Outdoor LiDAR with a free vocabulary.} \name\ labels nuScenes sweeps from geometry only, with a vocabulary typed by the user. Classes marked $\star$, such as \textit{road}, \textit{tree}, \textit{building}, or \textit{street light}, are not part of the nuScenes label set; they come from the open-vocabulary predicate, not from training labels.}
\label{fig:outdoor}
\vspace{-1em}
\end{figure}

\noindent\textbf{Object-level evidence.} \textbf{Tab.~\ref{tab:semantics}} supports our key insight with geometry-only evidence. Pooling the \emph{same} OpenScene features over objects instead of points improves ScanNet from 52.0 to 57.2 mIoU, and the product of experts with the relay adds another 1.0. On nuScenes, \name\ improves over both experts by more than 5 points, and it also labels outdoor classes outside the nuScenes label set (\textbf{Fig.~\ref{fig:outdoor}}). SemanticKITTI is the one loss: the nuScenes dense model applied to KITTI fails on ground classes, \eg 0.0 IoU on \textit{terrain}, although \name\ still improves objects such as \textit{other-vehicle} (2.9 to 11.9 IoU).

\begin{table}[t]
\caption{Zero-shot fa\c{c}ades (UnderOneFacade~\cite{underonefacade} test, 17 fa\c{c}ades, 254M points, no fa\c{c}ade data in any model). Top: semantic segmentation, mIoU (15 fine / 5 coarse classes). Bottom: corrective clicks on 1{,}603 parts, same crops and clicks.}
\label{tab:facade}
\centering
\footnotesize
\setlength{\tabcolsep}{4pt}
\begin{tabular}{@{}lcc@{}}
\toprule
semantic segmentation & fine & coarse\\
\midrule
OpenScene 3D, point-wise & 8.4 & 29.8\\
OpenShape on \name's masks & 4.2 & 15.4\\
render-then-lift (best: Grounded-SAM) & 6.1 & 16.6\\
\name, mask-anchored pooling & \best{9.0} & \best{31.8}\\
\textit{supervised: other continent / in domain} & \textit{6.6--23.6 / 33.4} & \textit{25.7--40.8 / --}\\
\midrule
fa\c{c}ade parts, corrective clicks & IoU@5 & IoU@10\\
\midrule
SNAP (negative clicks ignored) & 10.1 & 10.1\\
\name, decoder + token tuning & 37.4 & 49.4\\
InterObject3D~\cite{InterObject3D} / AGILE3D~\cite{AGILE3D} & 56.8 / 57.6 & 70.6 / 70.1\\
Point-SAM~\cite{POINT-SAM} & \best{64.1} & \best{71.9}\\
\bottomrule
\end{tabular}
\vspace{-1em}
\end{table}

\vspace{0.3em}
\noindent\textbf{Out of domain: fa\c{c}ades.} \textbf{Tab.~\ref{tab:facade}} is a stress test: no component saw fa\c{c}ade data, the configuration was chosen on 22 validation fa\c{c}ades, and every raw test point is scored. Object-anchored pooling is the best zero-shot method, ahead of point-wise OpenScene, of OpenShape labelling the very same masks, and of render-then-lift pipelines that see real colour, while \name\ uses XYZ only. It lands inside the range of fa\c{c}ade-trained networks moved to another continent, but far below in-domain training (9.0 vs.\ 33.4 fine mIoU). The limit is the proposals: windows, mouldings, and balconies lie on one wall surface, and object-level masks do not separate them (wall 44 IoU; window 0). Even an oracle naming every proposal correctly reaches only 18 to 21 mIoU. Negative clicks more than triple SNAP's IoU@5 on fa\c{c}ade parts, but dedicated click segmenters remain 19 to 27 points ahead, and part search fails for every zero-shot system we tried (at most 3.3 AP25).

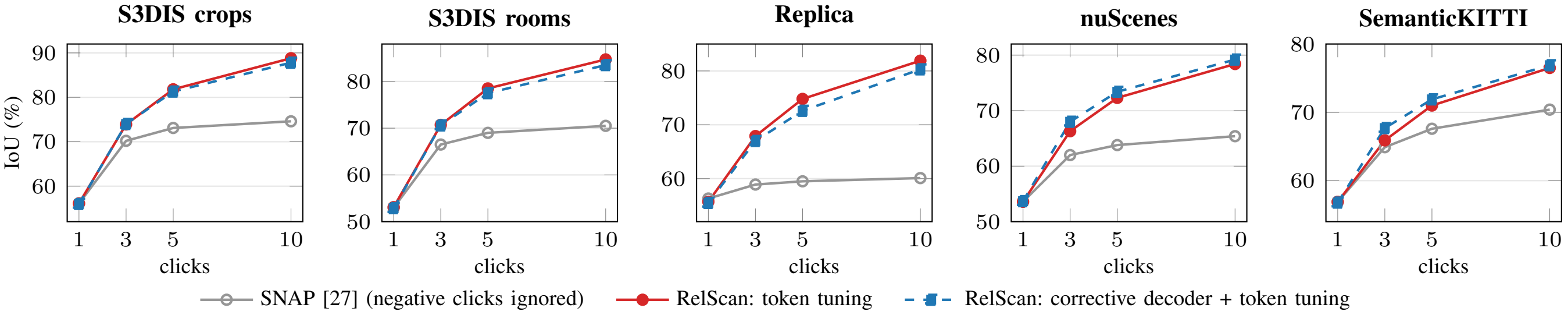
\begin{figure*}[t]
\centering
\begin{tikzpicture}
\begin{groupplot}[
  group style={group size=5 by 1, horizontal sep=0.9cm},
  width=0.235\textwidth, height=3.6cm,
  xmin=0.5, xmax=10.5, xtick={1,3,5,10},
  ymajorgrids, grid style={gray!20},
  xlabel={clicks}, xlabel style={font=\scriptsize, yshift=3pt},
  ticklabel style={font=\scriptsize},
  title style={font=\footnotesize\bfseries, yshift=-4pt},
  every axis plot/.append style={thick, mark size=1.6pt},
]
\nextgroupplot[title={S3DIS crops}, ylabel={IoU (\%)}, ylabel style={font=\scriptsize, yshift=-4pt}, ymin=52, ymax=92]
\addplot[cbase, mark=o] coordinates {(1,56.1)(3,70.2)(5,73.1)(10,74.6)};
\addplot[cours, mark=*] coordinates {(1,56.1)(3,73.9)(5,81.8)(10,88.8)};
\addplot[cdec, mark=square*, dashed] coordinates {(1,56.0)(3,74.0)(5,81.3)(10,87.8)};
\nextgroupplot[title={S3DIS rooms}, ymin=50, ymax=88]
\addplot[cbase, mark=o] coordinates {(1,53.0)(3,66.5)(5,69.0)(10,70.5)};
\addplot[cours, mark=*] coordinates {(1,53.1)(3,70.7)(5,78.5)(10,84.7)};
\addplot[cdec, mark=square*, dashed] coordinates {(1,52.9)(3,70.6)(5,77.5)(10,83.5)};
\nextgroupplot[title={Replica}, ymin=52, ymax=85]
\addplot[cbase, mark=o] coordinates {(1,56.3)(3,58.9)(5,59.5)(10,60.1)};
\addplot[cours, mark=*] coordinates {(1,55.7)(3,67.9)(5,74.8)(10,81.9)};
\addplot[cdec, mark=square*, dashed] coordinates {(1,55.5)(3,67.0)(5,72.6)(10,80.3)};
\nextgroupplot[title={nuScenes}, ymin=50, ymax=82]
\addplot[cbase, mark=o] coordinates {(1,53.6)(3,62.0)(5,63.8)(10,65.4)};
\addplot[cours, mark=*] coordinates {(1,53.6)(3,66.3)(5,72.3)(10,78.4)};
\addplot[cdec, mark=square*, dashed] coordinates {(1,53.7)(3,68.0)(5,73.4)(10,79.2)};
\nextgroupplot[title={SemanticKITTI}, ymin=54, ymax=80,
  legend to name=neglegend, legend columns=3, legend style={font=\scriptsize, draw=none, /tikz/every even column/.append style={column sep=8pt}}]
\addplot[cbase, mark=o] coordinates {(1,56.9)(3,64.9)(5,67.6)(10,70.4)};
\addplot[cours, mark=*] coordinates {(1,56.9)(3,65.9)(5,71.0)(10,76.5)};
\addplot[cdec, mark=square*, dashed] coordinates {(1,56.8)(3,67.7)(5,71.9)(10,76.9)};
\legend{SNAP~\cite{snap} (negative clicks ignored), \name: token tuning, \name: corrective decoder + token tuning}
\end{groupplot}
\end{tikzpicture}
\\[-2pt]\ref{neglegend}
\vspace{-0.6em}
\caption{\textbf{Corrective clicking with positive and negative clicks.} Every method receives the same click sequence: each click goes to the center of the larger error region and is negative on false positives. A positive-only segmenter ignores negative clicks and plateaus, \eg 59.5 to 60.1 IoU from 5 to 10 clicks on Replica. Training-free token tuning (Eq.~\ref{eq:ttt}) removes the plateau on all five datasets. The trained corrective decoder adds most on the outdoor domains it was trained on. S3DIS and Replica are not seen by any trained component.}
\label{fig:negclicks}
\vspace{-1em}
\end{figure*}

\vspace{0.3em}
\noindent\textbf{Negative clicks.} \textbf{Fig.~\ref{fig:negclicks}} compares corrective clicking on five datasets with identical click sequences. Ignoring negative clicks leads to a plateau, \eg 59.5 to 60.1 IoU from 5 to 10 clicks on Replica. Training-free token tuning improves IoU@10 over this baseline by 6.1 to 21.8 points on all five datasets, and the corrective decoder adds most on the outdoor domains it was trained on.

\begin{table}[t]
\caption{Click-to-name top-1 accuracy (\%) on Matterport3D-160 with Qwen2.5-VL-7B: 212 clicks on all classes, 262 clicks on unseen classes. Run-to-run noise is about $\pm3$ points.}
\label{tab:naming}
\centering
\footnotesize
\setlength{\tabcolsep}{5pt}
\begin{tabular}{@{}lcc@{}}
\toprule
method & all & unseen\\
\midrule
SNAP~\cite{snap} text head & 30.7 & 12.2 \\
VLM, free naming & 18.9 & 6.5 \\
3D evidence only (Eq.~\ref{eq:poe}) & 35.4 & 16.4 \\
\name: 3D proposes, VLM chooses & \best{40.1} & \best{17.2} \\
\bottomrule
\end{tabular}
\vspace{-1em}
\end{table}

\vspace{0.3em}
\noindent\textbf{Naming and text prompts.} \textbf{Tab.~\ref{tab:naming}} shows that neither source of evidence is enough alone: free VLM naming of point-cloud renderings reaches 18.9\%, and 3D evidence alone 35.4\%, while letting 3D propose and the VLM choose reaches 40.1\%. The text decoder reaches 27.2 mIoU on S3DIS, which it never saw, compared with 20.0 for the training-free click oracle.

\subsection{In the Wild: Phone Videos}
\label{sec:exp_wild}

\begin{figure}[t]
\centering
\includegraphics[width=0.92\columnwidth]{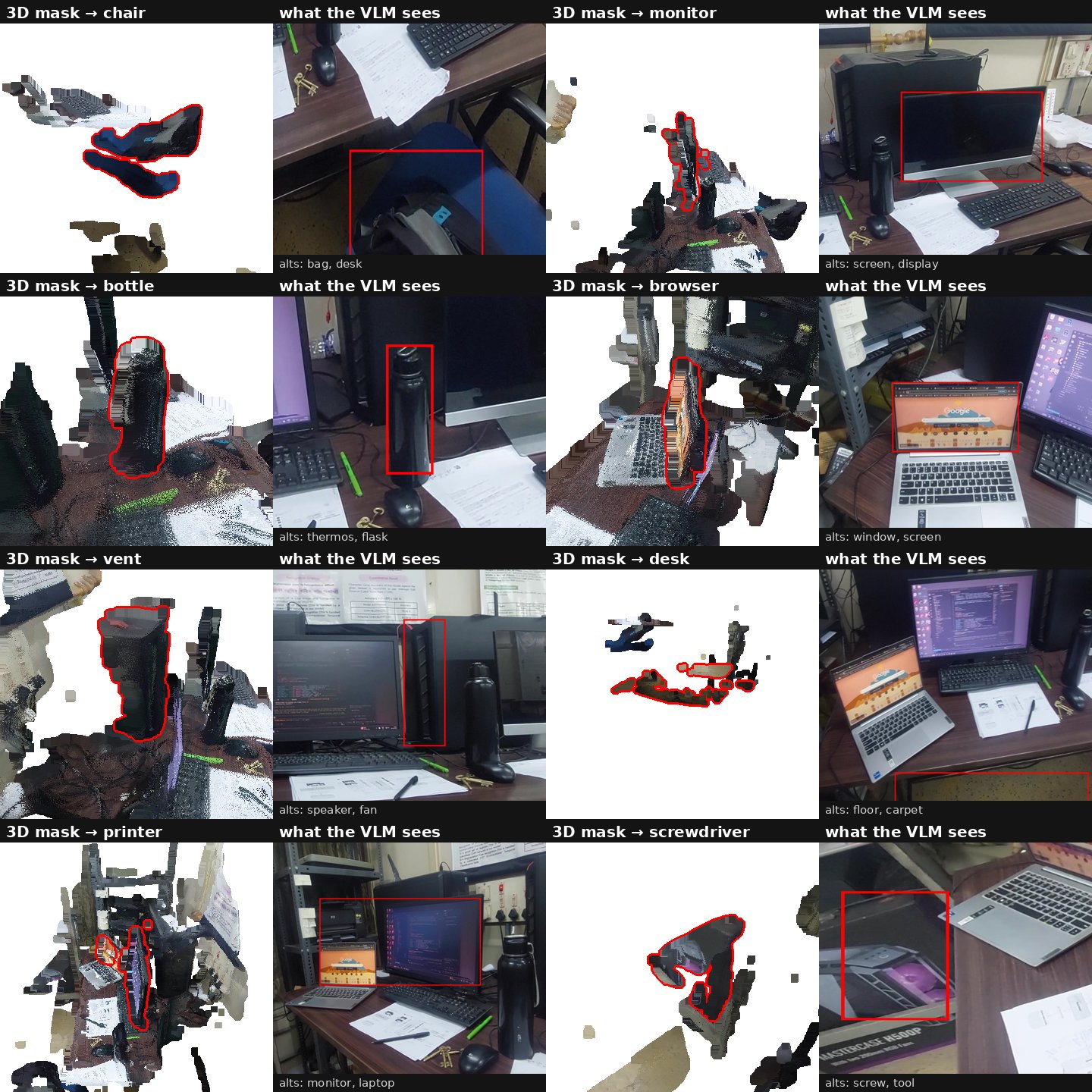}
\vspace{-0.6em}
\caption{\textbf{Photo-grounded naming on a phone video} of a lab desk (83~s, reconstructed with VGGT). For each clicked 3D mask (left of each pair), the VLM names a crop of the original video frame (right), and the alternatives are its next answers. Six of eight objects are named correctly (chair, monitor, bottle, PC-tower side as ``vent'', desk, printer). The two errors are ``browser'' for a laptop screen, where the VLM reads the screen content, and ``screwdriver'' for a PC-case box.}
\label{fig:phone}
\vspace{-1em}
\end{figure}

We reconstruct an 83~s phone video of a lab desk into a metric scene of 1.09M points. Photo-grounded naming names six of eight clicked objects correctly (\textbf{Fig.~\ref{fig:phone}}). On the 8 Replica sequences from 60 RGB frames each, without depth or poses, cameras are accurate (4.2~cm error), but the monocular metric scale is off by 20 to 42\%, the dominant failure: image evidence reaches 10.4 mIoU with the estimated scale and 17.5 with the correct one. A scene-level guard against out-of-distribution dense features either misses partial collapses or fires on clean scans.

\subsection{Discussion and Limitations}
\label{sec:limitations}
Image-based systems are strong on long-tail objects, and the newest online system on semantic segmentation; \name\ has the tightest instances and adds probabilistic predicates, relational queries, query-time refinement, and building-scale joins on top of whatever evidence is available.

\vspace{0.3em}
\noindent\textbf{Absent concepts and answer sets.} Our benchmarks, like prior work, query only present concepts and score rankings, but users also ask for absent things and want a \emph{set} of answers, possibly empty. Following SAM~3~\cite{sam3}, we queried every class in every scene and scored answer sets with cgF1 (localization F1 times presence MCC). The softmax probabilities are then too low for true objects (median 0.07 from geometry), so $P>0.5$ returns too few answers, and with a tuned threshold \ovql\ only ties tuned cosine. A class-agnostic membership head, a logistic regression over per-expert evidence with one threshold chosen on development scenes, changes this: in a single pre-registered test on ScanNet200 val (312 scenes, 61{,}464 queries), it reaches 21.8 cgF1 from geometry and 28.9 with images, against 7.3 and 19.0 for the best tuned baseline, with higher AP and answers for only 2.3 to 2.4\% of absent classes. It changes how \IS\ is scored, not the data model or \ovql.


\section{Conclusion}
\label{sec:conclusion}
We presented \name, which treats a 3D scan as an open-vocabulary object database: a scan is ingested once into an object relation, open-vocabulary predicates receive probabilities through competition with a background vocabulary, and \ovql\ composes them with spatial and boolean operators. Spatial joins stay exact and fast up to 1.2 million objects, and cracking with admission control improves the relation without storing spurious objects. The stored objects have the tightest instances among recent systems, and evaluating a query's structure gives more accurate relational answers with calibrated scores. Next, we plan to return answer sets that include absent concepts, and to add part-level proposals.

\section{Acknowledgment}

The authors sincerely thank Prof. Ujjwal Bhattacharya and Dr. Aruni RoyChowdhury for their valuable reviews, constructive feedback, and insightful suggestions, which helped improve the quality, presentation, and relevance of this work. A special thanks to NIT Warangal Big Data Lab for the compute.

The authors disclose that AI-assisted tools were used during manuscript preparation solely for paragraph-level phrasing and grammatical corrections also, during certain code implementation.

\bibliographystyle{IEEEtran}
\bibliography{main}

\begin{thebibliography}{10}
\providecommand{\url}[1]{#1}
\csname url@samestyle\endcsname
\providecommand{\newblock}{\relax}
\providecommand{\bibinfo}[2]{#2}
\providecommand{\BIBentrySTDinterwordspacing}{\spaceskip=0pt\relax}
\providecommand{\BIBentryALTinterwordstretchfactor}{4}
\providecommand{\BIBentryALTinterwordspacing}{\spaceskip=\fontdimen2\font plus
\BIBentryALTinterwordstretchfactor\fontdimen3\font minus \fontdimen4\font\relax}
\providecommand{\BIBforeignlanguage}[2]{{%
\expandafter\ifx\csname l@#1\endcsname\relax
\typeout{** WARNING: IEEEtran.bst: No hyphenation pattern has been}%
\typeout{** loaded for the language `#1'. Using the pattern for}%
\typeout{** the default language instead.}%
\else
\language=\csname l@#1\endcsname
\fi
#2}}
\providecommand{\BIBdecl}{\relax}
\BIBdecl

\bibitem{scannet}
A.~Dai, A.~X. Chang, M.~Savva, M.~Halber, T.~Funkhouser, and M.~Nie{\ss}ner, ``Scannet: Richly-annotated 3d reconstructions of indoor scenes,'' in \emph{Proceedings of the IEEE Conference on Computer Vision and Pattern Recognition}, 2017, pp. 5828--5839.

\bibitem{s3dis}
I.~Armeni, O.~Sener, A.~R. Zamir, H.~Jiang, I.~Brilakis, M.~Fischer, and S.~Savarese, ``3d semantic parsing of large-scale indoor spaces,'' in \emph{2016 IEEE Conference on Computer Vision and Pattern Recognition (CVPR)}, 2016, pp. 1534--1543.

\bibitem{nuscenes}
\BIBentryALTinterwordspacing
H.~Caesar, V.~Bankiti, A.~H. Lang, S.~Vora, V.~E. Liong, Q.~Xu, A.~Krishnan, Y.~Pan, G.~Baldan, and O.~Beijbom, ``nuscenes: A multimodal dataset for autonomous driving,'' 2020. [Online]. Available: \url{https://arxiv.org/abs/1903.11027}
\BIBentrySTDinterwordspacing

\bibitem{Peng2023OpenScene}
S.~Peng, K.~Genova, C.~M. Jiang, A.~Tagliasacchi, M.~Pollefeys, and T.~Funkhouser, ``Openscene: 3d scene understanding with open vocabularies,'' in \emph{CVPR}, 2023.

\bibitem{openmask3d}
A.~Takmaz, E.~Fedele, R.~W. Sumner, M.~Pollefeys, F.~Tombari, and F.~Engelmann, ``{OpenMask3D}: Open-vocabulary {3D} instance segmentation,'' in \emph{Advances in Neural Information Processing Systems (NeurIPS)}, 2023.

\bibitem{takmaz2025search3d}
A.~Takmaz, A.~Delitzas, R.~W. Sumner, F.~Engelmann, J.~Wald, and F.~Tombari, ``{Search3D}: Hierarchical open-vocabulary {3D} segmentation,'' \emph{IEEE Robotics and Automation Letters}, 2025.

\bibitem{deng2026ovimap}
Z.~Deng, F.~Tombari, M.~Pollefeys, J.~Wald, and D.~Barath, ``{OVI-MAP}: Open-vocabulary instance-semantic mapping,'' in \emph{IEEE/CVF Conference on Computer Vision and Pattern Recognition (CVPR)}, 2026, pp. 12\,606--12\,616.

\bibitem{suciu2011probabilistic}
D.~Suciu, D.~Olteanu, C.~R{\'e}, and C.~Koch, \emph{Probabilistic Databases}, ser. Synthesis Lectures on Data Management.\hskip 1em plus 0.5em minus 0.4em\relax Morgan \& Claypool, 2011.

\bibitem{idreos2007cracking}
S.~Idreos, M.~L. Kersten, and S.~Manegold, ``Database cracking,'' in \emph{Conference on Innovative Data Systems Research (CIDR)}, 2007, pp. 68--78.

\bibitem{conceptgraphs}
Q.~Gu, A.~Kuwajerwala, S.~Morin, K.~M. Jatavallabhula, B.~Sen, A.~Agarwal, C.~Rivera, W.~Paul, K.~Ellis, R.~Chellappa \emph{et~al.}, ``{ConceptGraphs}: Open-vocabulary {3D} scene graphs for perception and planning,'' in \emph{IEEE International Conference on Robotics and Automation (ICRA)}, 2024, pp. 5021--5028.

\bibitem{werby2024hovsg}
A.~Werby, C.~Huang, M.~B{\"u}chner, A.~Valada, and W.~Burgard, ``Hierarchical open-vocabulary {3D} scene graphs for language-grounded robot navigation,'' in \emph{Robotics: Science and Systems (RSS)}, 2024.

\bibitem{koch2024open3dsg}
S.~Koch, N.~Vaskevicius, M.~Colosi, P.~Hermosilla, and T.~Ropinski, ``{Open3DSG}: Open-vocabulary {3D} scene graphs from point clouds with queryable objects and open-set relationships,'' in \emph{IEEE/CVF Conference on Computer Vision and Pattern Recognition (CVPR)}, 2024, pp. 14\,183--14\,193.

\bibitem{martins2024ovoslam}
T.~B. Martins, M.~R. Oswald, and J.~Civera, ``{OVO-SLAM}: Open-vocabulary online simultaneous localization and mapping,'' \emph{arXiv preprint arXiv:2411.15043}, 2024.

\bibitem{conceptfusion}
K.~M. Jatavallabhula, A.~Kuwajerwala, Q.~Gu, M.~Omama, T.~Chen, A.~Maalouf, S.~Li, G.~Iyer, S.~Saryazdi, N.~Keetha \emph{et~al.}, ``{ConceptFusion}: Open-set multimodal {3D} mapping,'' in \emph{Robotics: Science and Systems (RSS)}, 2023.

\bibitem{clip}
\BIBentryALTinterwordspacing
A.~Radford, J.~W. Kim, C.~Hallacy, A.~Ramesh, G.~Goh, S.~Agarwal, G.~Sastry, A.~Askell, P.~Mishkin, J.~Clark, G.~Krueger, and I.~Sutskever, ``Learning transferable visual models from natural language supervision,'' 2021. [Online]. Available: \url{https://arxiv.org/abs/2103.00020}
\BIBentrySTDinterwordspacing

\bibitem{nguyen2024open3dis}
P.~D.~A. Nguyen, T.~D. Ngo, E.~Kalogerakis, C.~Gan, A.~Tran, C.~Pham, and K.~Nguyen, ``{Open3DIS}: Open-vocabulary {3D} instance segmentation with {2D} mask guidance,'' in \emph{IEEE/CVF Conference on Computer Vision and Pattern Recognition (CVPR)}, 2024.

\bibitem{zhai2023siglip}
X.~Zhai, B.~Mustafa, A.~Kolesnikov, and L.~Beyer, ``Sigmoid loss for language image pre-training,'' in \emph{IEEE/CVF International Conference on Computer Vision (ICCV)}, 2023, pp. 11\,975--11\,986.

\bibitem{detailsmatter}
S.~Jung \emph{et~al.}, ``Details matter for indoor open-vocabulary {3D} instance segmentation,'' in \emph{IEEE/CVF International Conference on Computer Vision (ICCV)}, 2025, arXiv:2507.23134.

\bibitem{chorus}
Y.~Li, Q.~Ma, R.~Yang, M.~Ma, B.~Ren, N.~Popovic, N.~Sebe, T.~Gevers, L.~Van~Gool, D.~P. Paudel, and M.~R. Oswald, ``Chorus: Multi-teacher pretraining for holistic 3d gaussian scene encoding,'' in \emph{Proceedings of the IEEE/CVF Conference on Computer Vision and Pattern Recognition (CVPR)}, June 2026, pp. 21\,431--21\,442.

\bibitem{sam3}
N.~Carion \emph{et~al.}, ``{SAM 3}: Segment anything with concepts,'' in \emph{International Conference on Learning Representations (ICLR)}, 2026, arXiv:2511.16719.

\bibitem{bbq}
S.~Linok \emph{et~al.}, ``Beyond bare queries: Open-vocabulary object grounding with {3D} scene graph,'' in \emph{IEEE International Conference on Robotics and Automation (ICRA)}, 2025, arXiv:2406.07113.

\bibitem{bieri2025houselayout3d}
V.~Bieri, M.-J. Rakotosaona, K.~Tateno, F.~Engelmann, and L.~Guibas, ``{HouseLayout3D}: A benchmark and training-free baseline for {3D} layout estimation in the wild,'' in \emph{Advances in Neural Information Processing Systems (NeurIPS), Datasets and Benchmarks Track}, 2025.

\bibitem{SAM}
A.~Kirillov, E.~Mintun, N.~Ravi, H.~Mao, C.~Rolland, L.~Gustafson, T.~Xiao, S.~Whitehead, A.~C. Berg, W.-Y. Lo \emph{et~al.}, ``Segment anything,'' in \emph{Proceedings of the IEEE/CVF International Conference on Computer Vision}, 2023.

\bibitem{AGILE3D}
Y.~Yue, S.~Mahadevan, J.~Schult, F.~Engelmann, B.~Leibe, K.~Schindler, and T.~Kontogianni, ``{AGILE3D: Attention Guided Interactive Multi-object 3D Segmentation},'' in \emph{International Conference on Learning Representations (ICLR)}, 2024.

\bibitem{POINT-SAM}
\BIBentryALTinterwordspacing
Y.~Zhou, J.~Gu, T.~Y. Chiang, F.~Xiang, and H.~Su, ``Point-sam: Promptable 3d segmentation model for point clouds,'' \emph{arXiv:2406.17741}, 2024. [Online]. Available: \url{https://arxiv.org/abs/2406.17741}
\BIBentrySTDinterwordspacing

\bibitem{interactive4D}
\BIBentryALTinterwordspacing
I.~Fradlin, I.~E. Zulfikar, K.~Yilmaz, T.~Kontogianni, and B.~Leibe, ``Interactive4d: Interactive 4d lidar segmentation,'' \emph{arXiv:2410.08206}, 2024. [Online]. Available: \url{https://arxiv.org/abs/2410.08206}
\BIBentrySTDinterwordspacing

\bibitem{snap}
A.~Gupta, H.~Wang, C.~Saunders, A.~RoyChowdhury, H.~Singh, and H.~Jiang, ``{SNAP}: Towards segmenting anything in any point cloud,'' in \emph{International Conference on 3D Vision (3DV)}, 2026.

\bibitem{kang2017noscope}
D.~Kang, J.~Emmons, F.~Abuzaid, P.~Bailis, and M.~Zaharia, ``{NoScope}: Optimizing neural network queries over video at scale,'' \emph{Proceedings of the VLDB Endowment}, vol.~10, no.~11, pp. 1586--1597, 2017.

\bibitem{kang2019blazeit}
D.~Kang, P.~Bailis, and M.~Zaharia, ``{BlazeIt}: Optimizing declarative aggregation and limit queries for neural network-based video analytics,'' \emph{Proceedings of the VLDB Endowment}, vol.~13, no.~4, pp. 533--546, 2019.

\bibitem{hsieh2018focus}
K.~Hsieh, G.~Ananthanarayanan, P.~Bodik, S.~Venkataraman, P.~Bahl, M.~Philipose, P.~B. Gibbons, and O.~Mutlu, ``Focus: Querying large video datasets with low latency and low cost,'' in \emph{USENIX Symposium on Operating Systems Design and Implementation (OSDI)}, 2018, pp. 269--286.

\bibitem{lu2018probabilistic}
Y.~Lu, A.~Chowdhery, S.~Kandula, and S.~Chaudhuri, ``Accelerating machine learning inference with probabilistic predicates,'' in \emph{ACM SIGMOD International Conference on Management of Data}, 2018, pp. 1493--1508.

\bibitem{patel2024lotus}
\BIBentryALTinterwordspacing
L.~Patel, S.~Jha, M.~Pan, H.~Gupta, P.~Asawa, C.~Guestrin, and M.~Zaharia, ``Semantic operators: A declarative model for rich, ai-based data processing,'' 2025. [Online]. Available: \url{https://arxiv.org/abs/2407.11418}
\BIBentrySTDinterwordspacing

\bibitem{liu2025palimpzest}
C.~Liu, M.~Russo, M.~Cafarella, L.~Cao, P.~B. Chen, Z.~Chen, M.~Franklin, T.~Kraska, S.~Madden, R.~Shahout, and G.~Vitagliano, ``Palimpzest: Optimizing {AI}-powered analytics with declarative query processing,'' in \emph{Conference on Innovative Data Systems Research (CIDR)}, 2025.

\bibitem{wang2021milvus}
J.~Wang, X.~Yi, R.~Guo, H.~Jin, P.~Xu, S.~Li, X.~Wang, X.~Guo, C.~Li, X.~Xu \emph{et~al.}, ``Milvus: A purpose-built vector data management system,'' in \emph{ACM SIGMOD International Conference on Management of Data}, 2021, pp. 2614--2627.

\bibitem{guttman1984rtree}
A.~Guttman, ``R-trees: A dynamic index structure for spatial searching,'' in \emph{ACM SIGMOD International Conference on Management of Data}, 1984, pp. 47--57.

\bibitem{brinkhoff1993spatialjoin}
T.~Brinkhoff, H.-P. Kriegel, and B.~Seeger, ``Efficient processing of spatial joins using {R}-trees,'' in \emph{ACM SIGMOD International Conference on Management of Data}, 1993, pp. 237--246.

\bibitem{dalvi2007efficient}
N.~Dalvi and D.~Suciu, ``Efficient query evaluation on probabilistic databases,'' \emph{The VLDB Journal}, vol.~16, no.~4, pp. 523--544, 2007.

\bibitem{halim2012stochastic}
F.~Halim, S.~Idreos, P.~Karras, and R.~H.~C. Yap, ``Stochastic database cracking: Towards robust adaptive indexing in main-memory column-stores,'' \emph{Proceedings of the VLDB Endowment}, vol.~5, no.~6, pp. 502--513, 2012.

\bibitem{hinton2002poe}
G.~E. Hinton, ``Training products of experts by minimizing contrastive divergence,'' \emph{Neural Computation}, vol.~14, no.~8, pp. 1771--1800, 2002.

\bibitem{lvis}
A.~Gupta, P.~Doll{\'a}r, and R.~Girshick, ``{LVIS}: A dataset for large vocabulary instance segmentation,'' in \emph{IEEE/CVF Conference on Computer Vision and Pattern Recognition (CVPR)}, 2019, pp. 5356--5364.

\bibitem{qwen25vl}
S.~Bai, K.~Chen, X.~Liu, J.~Wang, W.~Ge, S.~Song, K.~Dang, P.~Wang, S.~Wang, J.~Tang \emph{et~al.}, ``{Qwen2.5-VL} technical report,'' \emph{arXiv preprint arXiv:2502.13923}, 2025.

\bibitem{vggt}
J.~Wang, M.~Chen, N.~Karaev, A.~Vedaldi, C.~Rupprecht, and D.~Novotny, ``{VGGT}: Visual geometry grounded transformer,'' in \emph{IEEE/CVF Conference on Computer Vision and Pattern Recognition (CVPR)}, 2025, pp. 5294--5306.

\bibitem{depthanythingv2}
L.~Yang, B.~Kang, Z.~Huang, Z.~Zhao, X.~Xu, J.~Feng, and H.~Zhao, ``Depth anything {V2},'' in \emph{Advances in Neural Information Processing Systems (NeurIPS)}, 2024.

\bibitem{straub2019replicadatasetdigitalreplica}
\BIBentryALTinterwordspacing
J.~Straub, T.~Whelan, L.~Ma, Y.~Chen, E.~Wijmans, S.~Green, J.~J. Engel, R.~Mur-Artal, C.~Ren, S.~Verma, A.~Clarkson, M.~Yan, B.~Budge, Y.~Yan, X.~Pan, J.~Yon, Y.~Zou, K.~Leon, N.~Carter, J.~Briales, T.~Gillingham, E.~Mueggler, L.~Pesqueira, M.~Savva, D.~Batra, H.~M. Strasdat, R.~D. Nardi, M.~Goesele, S.~Lovegrove, and R.~Newcombe, ``The replica dataset: A digital replica of indoor spaces,'' 2019. [Online]. Available: \url{https://arxiv.org/abs/1906.05797}
\BIBentrySTDinterwordspacing

\bibitem{rozenberszki2022scannet200}
D.~Rozenberszki, O.~Litany, and A.~Dai, ``Language-grounded indoor {3D} semantic segmentation in the wild,'' in \emph{European Conference on Computer Vision (ECCV)}, 2022, pp. 125--141.

\bibitem{Matterport3D}
A.~Chang, A.~Dai, T.~Funkhouser, M.~Halber, M.~Niessner, M.~Savva, S.~Song, A.~Zeng, and Y.~Zhang, ``Matterport3d: Learning from rgb-d data in indoor environments,'' \emph{International Conference on 3D Vision (3DV)}, 2017.

\bibitem{semantickitti}
J.~Behley, M.~Garbade, A.~Milioto, J.~Quenzel, S.~Behnke, C.~Stachniss, and J.~Gall, ``{SemanticKITTI: A Dataset for Semantic Scene Understanding of LiDAR Sequences},'' in \emph{Proc. of the IEEE/CVF International Conf.~on Computer Vision (ICCV)}, 2019.

\bibitem{zhao2024openscan}
Y.~Zhao, J.~Lin, S.~Ye, Q.~Pang, and R.~W.~H. Lau, ``{OpenScan}: A benchmark for generalized open-vocabulary {3D} scene understanding,'' \emph{arXiv preprint arXiv:2408.11030}, 2024.

\bibitem{underonefacade}
Y.~Wang \emph{et~al.}, ``{UnderOneFacade}: Worldwide facade semantic segmentation benchmark dataset,'' in \emph{European Conference on Computer Vision (ECCV)}, 2026, arXiv:2607.02018.

\bibitem{Schult23ICRA}
J.~Schult, F.~Engelmann, A.~Hermans, O.~Litany, S.~Tang, and B.~Leibe, ``{Mask3D: Mask Transformer for 3D Semantic Instance Segmentation},'' in \emph{{International Conference on Robotics and Automation (ICRA)}}, 2023.

\bibitem{Segment3D}
\BIBentryALTinterwordspacing
R.~Huang, S.~Peng, A.~Takmaz, F.~Tombari, M.~Pollefeys, S.~Song, G.~Huang, and F.~Engelmann, ``Segment3d: Learning fine-grained class-agnostic 3d segmentation without manual labels,'' \emph{arXiv:2312.17232}, 2023. [Online]. Available: \url{https://arxiv.org/abs/2312.17232}
\BIBentrySTDinterwordspacing

\bibitem{InterObject3D}
T.~Kontogianni, E.~Celikkan, S.~Tang, and K.~Schindler, ``Interactive object segmentation in 3d point clouds,'' in \emph{2023 IEEE International Conference on Robotics and Automation (ICRA)}.\hskip 1em plus 0.5em minus 0.4em\relax IEEE, 2023, pp. 2891--2897.

\end{thebibliography}

\end{document}